\documentclass{article}

\usepackage[main, final]{neurips_2026}

\usepackage[utf8]{inputenc} 
\usepackage[T1]{fontenc}    
\usepackage{url}            
\usepackage{booktabs}       
\usepackage{amsfonts}       
\usepackage{nicefrac}       
\usepackage{microtype}      
\usepackage{xcolor}         
\usepackage{enumitem}

\usepackage{graphicx}
\usepackage{amsmath}
\usepackage{amssymb}
\usepackage{multirow}
\usepackage{algorithm}
\usepackage{algpseudocode}
\usepackage{float}
\usepackage{hyperref}       
\title{CCDiff: Inverse Canonical Correlation Analysis for \\
     Discovering Visual Differences in Natural Language}

\author{%
  Neelesh Bisht\thanks{Equal contribution.} \quad
  Xingjian Li\footnotemark[1]\hspace{0.5em}\thanks{Corresponding authors: Xingjian Li and Min Xu.} \quad
  Zihan Li \quad
  Bo Jiang \\
  \bfseries Runmin Jiang \quad
  Mostofa Rafid Uddin \quad
  Yang Liu \quad
  Min Xu\footnotemark[2] \\
  Carnegie Mellon University\\
  5000 Forbes Avenue, Pittsburgh, PA 15213, United States\\
  \texttt{\{xingjia2,mxu1\}@cs.cmu.edu}
}

\begin{document}

\maketitle

\begin{abstract}
Set-level visual difference discovery is increasingly important for dataset auditing and for understanding model behavior under distribution shift, yet manually inspecting thousands of images is impractical. This motivates the emerging task of \emph{set difference captioning}, i.e., describing concepts that are more often true for one image set than another. Different from existing approaches which heavily rely on large language models (LLMs), incurring substantial computational cost in terms of time and tokens, we introduce \textbf{CCDiff}, an efficient, auditable, statistically grounded, and training-free framework for set difference captioning that significantly reduces LLM dependence during core difference discovery, achieving over $2\times$ speedup and reducing token usage to zero. CCDiff operates in three stages: constructing a shared pool of candidate concepts from domain vocabularies or lightweight captioning models, filtering candidates to obtain set-specific concept pools, and performing \emph{inverse} canonical correlation analysis (CCA) across sets to identify low-correlation directions that correspond to set differences. Candidate concepts are then ranked using a CCDiff score that balances inverse correlation with within-set representativeness. We evaluate CCDiff on VisDiffBench and further validate it on additional domains including MetaShift and MIMIC-CXR. Across benchmarks and real-world settings, CCDiff matches or exceeds prior LLM-based approaches while being substantially more efficient and scalable.
\end{abstract}
\section{Introduction}
\label{sec:intro}
The increasing deployment of machine learning models in real-world applications ranging from medical imaging~\citep{Erickson2017-oj} and autonomous driving~\citep{janai2021computervisionautonomousvehicles} to science~\citep{article}, has heightened concerns about their reliability under distribution shifts~\citep{park2021reliabletrustworthymachinelearning, 10.1007/s10462-023-10561-w, Stocco2021ConfidencedrivenWR}. When models encounter data that differs from their training distribution, performance can degrade significantly, posing serious risks in safety-critical domains~\citep{koh2021wildsbenchmarkinthewilddistribution, Perone2018UnsupervisedDA, alcorn2019strikewithposeneural, wang2022generalizingunseendomainssurvey}. These risks are further amplified in resource-constrained environments, such as low-infrastructure regions, where access to large-scale compute and proprietary AI tools is limited.
In such settings, researchers and engineers often need to reason about differences between entire datasets rather than individual samples, for example, comparing training and deployment data to diagnose distribution shifts~\citep{Eyuboglu2022DominoDS}, auditing datasets to uncover spurious correlations~\citep{ye2025cleverhansmiragecomprehensive}, or analyzing failures in deployed systems~\citep{jain2022distillingmodelfailuresdirections}. Similar situation arise in applied domains as well; for instance, a doctor may compare sets of medical images to understand how diseased cases differ from healthy ones~\citep{Hu_2023}. Supporting these workflows requires dataset-level explanations that are not only interpretable, but also computationally efficient and scalable under strict hardware and budget constraints. 

Motivated by these real-world scenarios, a new line of research has emerged that aims to explain distribution shifts in datasets from a data-centric perspective in natural language. 
The problem is formulated as \textit{Set Difference Captioning}: given two image sets $\mathcal{D}_A$ and $\mathcal{D}_B$, the goal is to discover natural language descriptions that are more often true in $\mathcal{D}_A$ than in $\mathcal{D}_B$. 
While captioning a single image is usually feasible, a main challenge here is to accurately capture the key differences between image sets. State-of-the-art solutions such as VisDiff~\citep{VisDiff} and GSCLIP~\citep{zhu2022gsclipframeworkexplaining} heavily rely on large language models (LLMs) to generate interpretable semantic descriptions from individual captions. When processing large datasets, these solutions become computationally expensive and impractical in resource-constrained environments.

To address these limitations, we propose CCDiff, an efficient and auditable framework for set difference captioning. CCDiff adapts classical CCA to improve the discovery and ranking modules. We refer to this adaptation as \textit{inverse-canonical correlation analysis (Inverse‑CCA)}, which identifies distinctive concepts by examining the least‑correlated directions between CLIP~\citep{radford2021learningtransferablevisualmodels} embeddings of images and candidate textual concepts. Specifically, we first apply cross-set CCA between images from one set and candidate text embeddings from the other, and then focus on canonical components with near-zero correlation, which correspond to textual directions that are poorly explained by the opposing image set. Based on general correlation statistics, our core algorithm is agnostic to the source of candidate concepts \footnote{They can be drawn from existing domain vocabularies, curated word lists, or a lightweight image‑captioning model.} and data domains. Crucially, it significantly reduces reliance on large language models during core difference discovery; it operates solely on CLIP embeddings and canonical correlation analysis, making it computationally efficient, scalable, and well‑suited for resource‑constrained environments.

On the VisDiffBench benchmark~\citep{VisDiff}, our method surpasses VisDiff on Acc@1 across all difficulty levels while significantly reducing LLM dependence during core difference discovery. We further validate our method on MetaShift and medical imaging dataset MIMIC-CXR~\citep{Johnson2019}, where CCDiff significantly outperforms VisDiff across all difficulty levels, demonstrating that it can capture subtle, domain-specific differences and is practical for use in critical areas such as healthcare. Beyond these benchmarks, CCDiff also uncovers meaningful differences in open-ended real-world settings (Section~\ref{sec:applications}). For example, it recovers the human presence failure mode of ResNet reported by VisDiff and additionally surfaces a previously unreported one, scene clutter, which is associated with a 7.4\% accuracy drop for ResNet-50. It further reveals that StableDiffusionV2 produces more saturated images with more white borders than StableDiffusionV1, and characterizes memorable images by close-up, attention-grabbing foregrounds rather than low-saliency, background-dominant scenes. By providing an accurate, efficient, and lightweight alternative, CCDiff makes set-difference captioning accessible in resource-constrained and specialized domains, enabling new applications that were previously impractical due to computational constraints.

Our main contributions can be summarized as follows. 

\noindent 1. We introduce CCDiff, a lightweight framework that discovers dataset-level visual differences directly from CLIP embeddings, significantly reducing LLM dependence during core difference discovery.

\noindent 2. We propose a novel inverse use of classical correlation analysis to solve the problem of multimodal difference discovery.

\noindent 3. CCDiff achieves superior or competitive accuracy on set difference captioning benchmarks in both general vision and medical domains across difficulty levels.




\begin{figure*}[t]
    \centering
    \includegraphics[width=\textwidth]{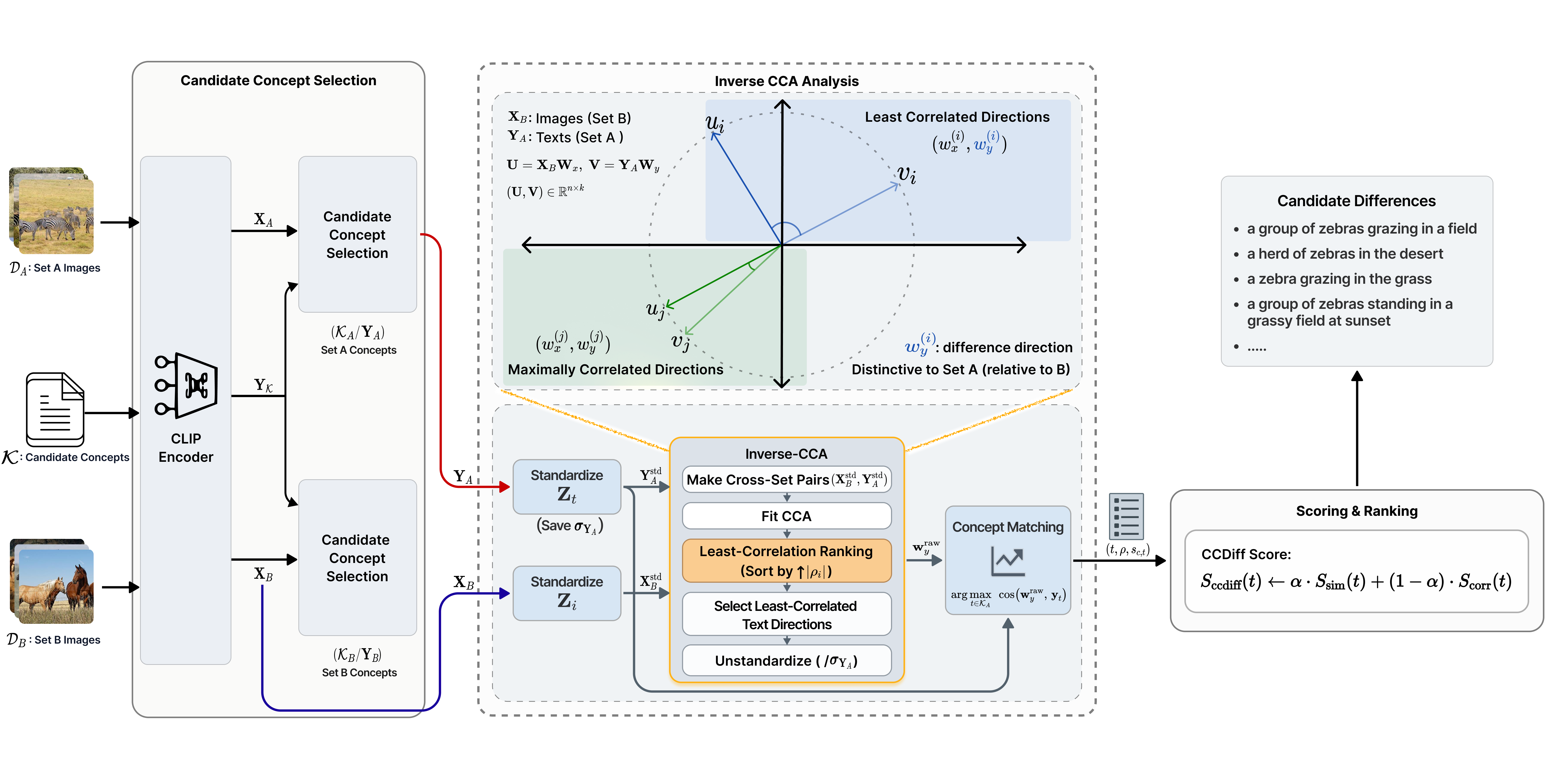}
\vspace{-9mm}
    \caption{\textbf{Overview of the CCDiff framework.} Given two image sets, CCDiff discovers set-level semantic differences using inverse CCA with significantly reduced LLM dependence. This figure illustrates a single directional comparison (e.g., concepts distinctive to set A relative to set B). The same procedure can be applied symmetrically by swapping the two sets to find concepts distinctive to the other set.}
    \label{fig:ccdiff_overview}
\vspace{-3mm}
\end{figure*}

\section{Related Works}
\label{sec:related_work}

Here we focus our discussion on two closely related topics, which are Set Difference Captioning and Canonical Correlation Analysis. A broader review of related directions is discussed in Appendix~\ref{app:RelatedWork}.

\subsection{Set Difference Captioning}
Different from the traditional task of image difference captioning~\citep{yao2022imagedifferencecaptioningpretraining, jhamtani2018learningdifferencespairssimilar, park2019robustchangecaptioning}, the emerging research of \emph{set difference captioning} focuses on dataset-level visual difference discovery and explanation by leveraging large vision language models. 
This task is critical in numerous real-world applications, including dataset auditing (e.g., comparing ImageNet with ImageNetV2), model debugging (identifying systematic failure modes), generative model analysis (contrasting different versions of diffusion models), out-of-distribution detection, cognitive studies (e.g., memorable vs. forgettable images), and data-centric AI workflows (guiding dataset curation). Methods such as VisDiff ~\citep{VisDiff}, GSCLIP~\citep{zhu2022gsclipframeworkexplaining} leverage generative capabilities together with vision–language representations to discover interpretable semantic descriptions that characterize how in-distribution and shifted datasets differ. 
However, their reliance on repeated inference with LLMs leads to substantial computational overhead at the ranking stage.
Another recent work proposes goal-conditioned discovery of distribution differences between text corpora through natural language predicates~\citep{zhong2023goaldrivendiscoverydistributional}. Similarly, much earlier work on difference captioning~\citep{alayrac2022flamingovisuallanguagemodel, li2023mimicitmultimodalincontextinstruction, li2025ottermultimodalmodelincontext, yao2022imagedifferencecaptioningpretraining} and change captioning~\citep{Chang_2023, DBLP:conf/iccv/KimKLPK21, Park_2019_ICCV} aims to describe visual differences between a single pair of images using natural language. While effective for pairwise comparison, these approaches are not designed to characterize differences across large image collections and thus do not scale to dataset-level analysis.


\begin{figure*}[t]
\small
    \centering
    \includegraphics[width=0.9\textwidth]{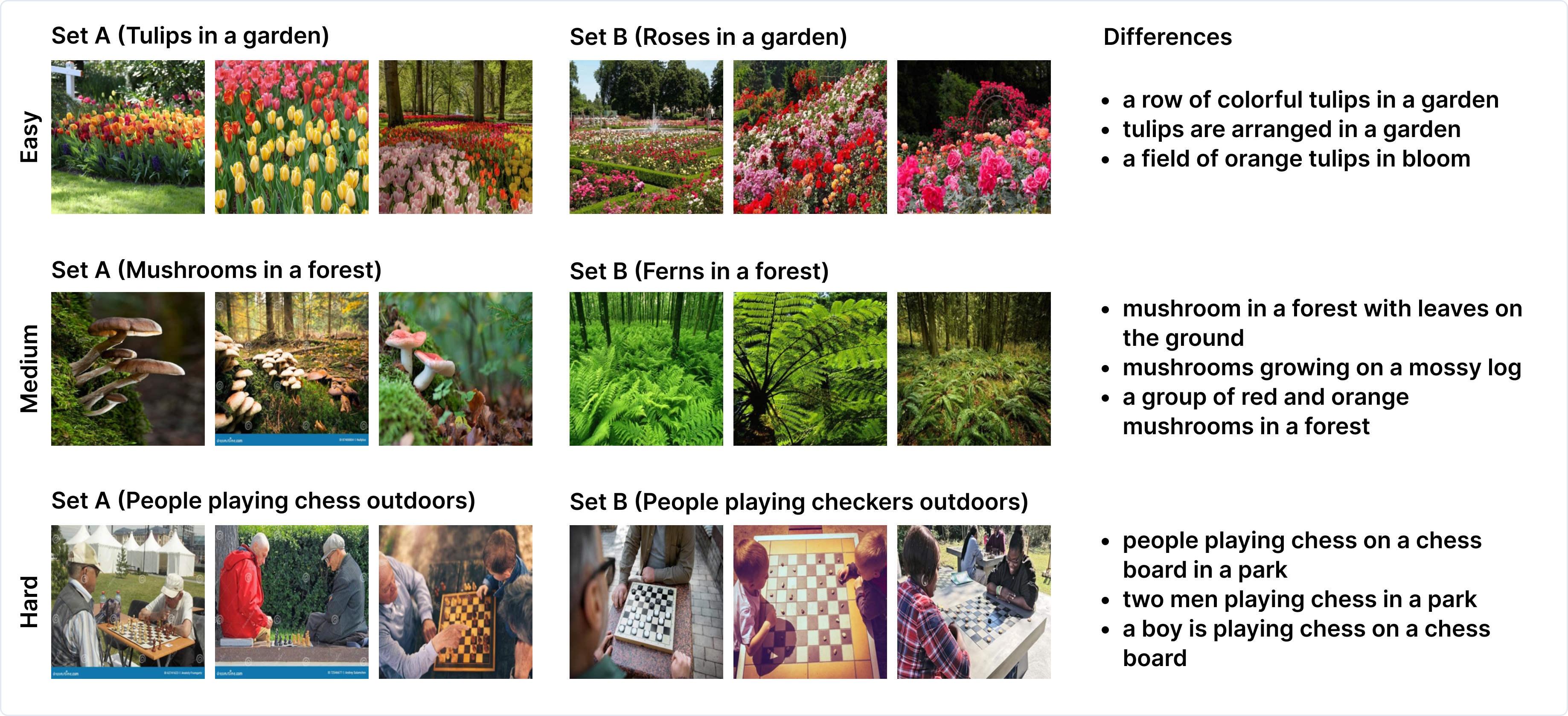}
    \caption{\textbf{Examples of CCDiff across difficulty levels.} Representative image-set pairs and the discovered textual differences for easy (top), medium (middle), and hard (bottom) comparisons. Easy cases differ by salient object categories (e.g., tulips vs. roses), medium cases require contextual discrimination within the same scene type (e.g., mushrooms vs. ferns in forests), and hard cases involve fine-grained semantic distinctions under similar visual contexts (e.g., chess vs. checkers played outdoors).}
    \label{fig:examples}
\vspace{-3mm}
\end{figure*}

\section{Our Method: CCDiff}

Given two image sets $\mathcal{D}_A$ and $\mathcal{D}_B$, the goal of set difference captioning is to generate natural language descriptions that are more true for $\mathcal{D}_A$ than $\mathcal{D}_B$ (and vice-versa). While prior work approaches this problem with a proposer-ranker framework, we take a simpler, direct, and statistically grounded approach. We introduce \textbf{CCDiff}\footnote{Code is available at \url{https://github.com/neeleshbisht99/CCDiff}.}, a method based on \textbf{Inverse Canonical Correlation Analysis (inverse-CCA)} that identifies distinctive textual concepts directly from multimodal embeddings, as illustrated in Figure~\ref{fig:ccdiff_overview} (see Appendix~\ref{app:cca} for details on CCA). Instead of generating and ranking difference candidates with large models, CCDiff analyzes the correlation structure between image and text embeddings using inverse-CCA in a shared representation space to surface concepts that characterize one image set and are either poorly explained or absent in the other.

\subsection{Overview}
\label{subec:overview}

CCDiff operates in three core stages:

\noindent \textbf{1. Candidate Concept Pool Creation:} We construct a shared pool of candidate textual concepts $\mathcal{K}$ that is agnostic to its source: it can be generated from any captioning model, collected from existing domain vocabularies, or curated from word lists.

\noindent \textbf{2. Candidate Concept Selection}: For each image set, we select the most relevant concepts by computing their average semantic similarity to the images in CLIP embedding space and retaining the top-k concepts. This yields set-specific concept pools that are representative of the underlying image distributions.

\noindent \textbf{3. Inverse CCA Analysis \& Ranking:} We apply CCA between image embeddings from one set and candidate concept embeddings from the \textit{other} set. We identify the \textit{least correlated} canonical components ("anti-correlated" directions) and map them back to candidate concepts to reveal or discover distinctive features. These candidates are then scored and ranked using a metric that combines inverse correlation with within-set similarity.

Together, these stages enable CCDiff to surface concise, interpretable descriptions of how two image sets differ at the dataset level, as illustrated in Figure~\ref{fig:examples}.

\subsection{Algorithm}
\label{subsec:algorithm}

The complete CCDiff algorithm is summarized in Algorithm~\ref{alg:ccdiff} in Appendix~\ref{app:cca}. For each image set $\mathcal{D}_s$ ($s \in \{A, B\}$), we denote the filtered set of candidate concepts as $\mathcal{K}_s$, the corresponding CLIP text embeddings as $\mathbf{Y}_s$ and the relevance score for the $j$-th concept as $s_{s,j}$, computed during candidate concept selection. For inverse CCA, we consider ordered pairs ${c,i} \in \{(A,B), (B,A)\}$, where $c$ denotes the set providing candidate concepts and $i$ denotes the set providing images, used for inverse correlation analysis. For each selected concept $t \in \mathcal{K}_c$, we denote its relevance score from candidate concept selection as $s_{c,t}$. We denote by $\rho$ the canonical correlation value associated with each CCA component that produces t. The final ranked lists of distinctive concepts are denoted by $\mathcal{L}_A$ and $\mathcal{L}_B$, corresponding to concepts that are more characteristic of $\mathcal{D}_A$ than $\mathcal{D}_B$, and vice-versa. The method operates in five sequential stages: (1) embedding images and the candidate concept pool via CLIP, (2) candidate concept selection to obtain set-specific candidate sets, (3) standardizing the embeddings, (4) performing inverse-CCA analysis to identify distinctive concepts, and (5) scoring and ranking the resulting candidates. Each stage is detailed in the following sections.

\subsection{Candidate Concept Generation}
\label{subsec:candidate-concept-generation}

We construct a shared pool of \emph{candidate concepts} $\mathcal{K}$ that captures visual attributes likely to appear across the image sets under comparison. In our implementation, this pool is generated by applying a vision language model (e.g., BLIP-2, used by default to remain consistent with baselines) to produce captions for images from both sets; any off-the-shelf image captioning model or existing domain vocabulary, or curated word list can be used. The resulting captions are treated as candidate concepts and aggregated into a unified `concept pool'.

Importantly, once embedded via CLIP, the entire difference discovery pipeline operates in the embedding space without further LLM API calls. This contrasts with existing methods such as VisDiff \citep{VisDiff}, which require repeated LLM inference for both proposal and ranking. In practical deployment, candidate concepts would typically come from existing domain-specific vocabularies, making CCDiff suitable for applications in resource-constrained real-world settings. This candidate concept pool serves as a lightweight source of visual descriptions from which set-specific concepts are later selected.

\subsection{Candidate Concept Selection}
\label{subsec:candidate-concept-selection}

To identify the most relevant candidate concepts for each image set, average semantic similarity is used. Given an image set $\mathcal{D}_s$ with $N_s$ images and a candidate concept pool $\mathcal{K}$, we first compute the cosine similarity between each normalized image embedding $\tilde{\mathbf{x}}_i$ and each normalized concept embedding $\tilde{\mathbf{y}}_j$. This yields a similarity matrix $\mathbf{S}_s \in \mathbb{R}^{N_s \times |\mathcal{K}|}$ where each entry $\mathbf{S}_s[i,j] = \cos(\tilde{\mathbf{x}}_i, \tilde{\mathbf{y}}_j)$.

We then compute the mean similarity for each concept across all images in the set:
\[
\mathbf{a}_s[j] = \frac{1}{N_s} \sum_{i=1}^{N_s} \mathbf{S}_s[i,j].
\]
The resulting vector $\mathbf{a}_s \in \mathbb{R}^{|\mathcal{K}|}$ is the relevance score for each candidate concept. We then select the top-$k$ concepts ranked by $\mathbf{a}_s$ to form set-specific candidate pools $\mathcal{K}_A$ and $\mathcal{K}_B$, with corresponding relevance score vectors $\mathbf{s}_A$ and $\mathbf{s}_B$ for the selected concepts (i.e., $\mathbf{s}_s = \mathbf{a}_s[I_s]$, where $I_s$ contains indices of the selected concepts).

\subsection{Inverse-CCA Analysis}
\label{subsec:inverse-cca}

The core of CCDiff is an \textbf{Inverse Canonical Correlation Analysis (Inverse-CCA)} method that identifies concepts that are distinctive to one image set relative to the other. Given the filtered candidate concept sets $\mathcal{K}_A$ and $\mathcal{K}_B$ and their corresponding CLIP embeddings, we perform Inverse-CCA to analyze cross-set correlations and extract directions that capture set-specific differences. Importantly, individual candidate concepts need not explicitly encode relative differences, inverse-CCA identifies distinguishing directions at the distribution level by analyzing cross-set correlations across the full candidate pool. Here, \textit{inverse} refers to selecting canonical components in increasing order of absolute correlation rather than selecting the most-correlated components, while \textit{back-projection} refers to mapping a selected canonical text direction from the standardized CCA solution into the raw CLIP embedding space.


\paragraph{Cross-Set CCA Analysis}
For each image set $s \in \{A, B\}$, we apply feature-wise standardization to both image embeddings $\mathbf{X}_s \in \mathbb{R}^{N_s \times d}$ and text embeddings $\mathbf{Y}_s \in \mathbb{R}^{|\mathcal{K}_s| \times d}$, yielding $\mathbf{X}_s^{\text{std}}$ and $\mathbf{Y}_s^{\text{std}}$. Given these standardized embeddings, to identify concepts distinctive to $\mathcal{D}_A$, we analyze the mismatch between images from $\mathcal{D}_B$ and candidate concepts from $\mathcal{D}_A$. We pair standardized image embeddings $\mathbf{X}_B^{\text{std}}$ with standardized text embeddings $\mathbf{Y}_A^{\text{std}}$ using modulo-based sampling, forming paired data $(\mathbf{X}_B^{\text{paired}}, \mathbf{Y}_A^{\text{paired}})$. We then apply CCA to find linear projections $\mathbf{w}_x$ and $\mathbf{w}_y$ that maximize correlation between the paired views:

\[
\rho = \text{corr}(\mathbf{X}_B^{\text{paired}} \mathbf{w}_x, \mathbf{Y}_A^{\text{paired}} \mathbf{w}_y).
\]

CCA yields $m$ component pairs $(\mathbf{w}_x^{(i)}, \mathbf{w}_y^{(i)})$ with corresponding correlations $\rho_i$, where $m = \min(n_{\text{components}}, d, n-1)$ and $n$ is the number of image-text pairs (which equals the number of images in the set providing the images, i.e., $n = N_i$ for image set $\mathcal{D}_i$). Capping the number of components at $m$ keeps the analysis well-posed when CCA reduces dimensionality. The \textbf{inverse-CCA} insight is that components with \textbf{low or near-zero correlation} correspond to directions in $\mathcal{D}_A$'s text space that are poorly explained by images from the opposing set $\mathcal{D}_B$, and thus capture set-specific attributes. We therefore sort components by the absolute correlation $|\rho_i|$ in ascending order. For each low correlation component $i$, we take the corresponding text-space direction $\mathbf{w}_y^{(i)}$ and map it back to the raw embedding space via: $\mathbf{w}_y^{\text{raw}} = \mathbf{w}_y^{(i)} / \boldsymbol{\sigma}_{\mathbf{Y}_A}$, where $\boldsymbol{\sigma}_{\mathbf{Y}_A}$ denotes the per-dimension standard deviation used during $\mathbf{Y}_A$'s standardization. This element-wise division undoes the feature-wise standardization for the selected text direction. We then $\ell_2$-normalize the back-projected direction, and its scale does not affect matching because cosine similarity is invariant to positive rescaling. After normalization we compute cosine similarity between $\mathbf{w}_y^{\text{raw}}$ and all original text embeddings in $\mathbf{Y}_A$, selecting the nearest concept $t_i$ as a candidate distinctive description for $\mathcal{D}_A$. We perform the same analysis in the opposite direction to identify concepts distinctive to $\mathcal{D}_B$, by pairing $\mathbf{X}_A^{\text{std}}$ and $\mathbf{Y}_B^{\text{std}}$ and repeating the procedure.

\subsection{Scoring \& Ranking Distinctive Concepts}
Each candidate concept $t$ receives a unified \textbf{CCDiff Score} that balances two factors:

\noindent \textbf{1. Inverse Correlation Score:} $S_{\text{corr}}(t) = 1- |\rho_i|$, where $\rho_i$ is the CCA correlation of the component that produced $t$. Higher values indicate lower correlation with the opposing set.    

\noindent \textbf{2. Within-Set Similarity Score:} $S_{\text{sim}}(t) = \frac{s_{c,t} - s_c^{\min}}{s_c^{\max} - s_c^{\min}}$, where $s_{c,t}$ is the relevance score for concept $t$ in set $c$ (from Section~\ref{subsec:candidate-concept-selection}), and $s_c^{\min}$ and $s_c^{\max}$ are the minimum and maximum relevance scores.


The final score is as follows:
\[
S_{\text{ccdiff}}(t) = \alpha \cdot S_{\text{sim}}(t) + (1 - \alpha) \cdot S_{\text{corr}}(t)
\]

where $\alpha$ is a weighting parameter determined empirically. This specific formulation prioritizes concepts that are both \textbf{distinctive} (low correlation with the opposing set) and \textbf{representative} (well-aligned within their own set). Without the relevance or similarity component, the method may select concepts that are distinctive but rare or poorly aligned with their own set; without the inverse correlation component, it may select concepts that are representative but not distinctive. By combining both factors, CCDiff identifies concepts that effectively differentiate between the two sets while remaining semantically meaningful within their source set. Appendix~\ref{app:controlled_synthetic_example} provides a controlled synthetic example showing that inverse correlation can rank a stronger cross-set difference above a salient but weaker foreground difference.

Finally, candidates are ranked by $S_{\text{ccdiff}}(t)$ in descending order. This yields two ranked lists: concepts distinctive to $\mathcal{D}_A$ relative to $\mathcal{D}_B$, and concepts distinctive to $\mathcal{D}_B$ relative to $\mathcal{D}_A$.


\begin{table*}[t]
\small
\centering
\caption{Results on VisDiffBench. CCDiff (with BLIP-2 captions and CLIP features) surpasses the best VisDiff pipelines (GPT-4V image-based and BLIP-2 + GPT-4 caption-based proposers with CLIP rankers) on Acc@1 across all difficulty levels, while significantly outperforming other proposer–ranker combinations and avoiding the use of GPT-4 during the core proposal and difference discovery stages. The three CCDiff variants using Linear (LK), Polynomial (PK), and Gaussian (GK) kernels show consistently high accuracy across all difficulty levels.}

\label{tab:visdiffbench}
\resizebox{\textwidth}{!}{%
\begin{tabular}{@{}l l l cc cc cc@{}}
\toprule
\multirow{2}{*}{Method} & \multirow{2}{*}{Proposer} & \multirow{2}{*}{Ranker} &
\multicolumn{2}{c}{PIS-Easy} &
\multicolumn{2}{c}{PIS-Medium} &
\multicolumn{2}{c}{PIS-Hard} \\
\cmidrule(lr){4-5}\cmidrule(lr){6-7}\cmidrule(l){8-9}
& & & Acc@1 & Acc@5 & Acc@1 & Acc@5 & Acc@1 & Acc@5 \\
\midrule
VisDiff & Feature (BLIP-2) & Feature (CLIP) & 0.48 & 0.69 & 0.13 & 0.33 & 0.12 & 0.23 \\
VisDiff & Image (LLaVA-1.5) & Feature (CLIP) & 0.71 & 0.81 & 0.39 & 0.49 & 0.28 & 0.43 \\
VisDiff & Caption (BLIP-2 + GPT-4) & Caption (Vicuna-1.5) & 0.60 & 0.92 & 0.49 & 0.77 & 0.31 & 0.61 \\
VisDiff & Caption (BLIP-2 + GPT-4) & Image (LLaVA-1.5) & 0.78 & 0.99 & 0.58 & 0.80 & 0.38 & 0.62 \\
VisDiff & Image (GPT-4V) & Feature (CLIP) & 0.95 & \textbf{1.00} & 0.75 & \textbf{0.87} & 0.57 & 0.74 \\
VisDiff & Caption (BLIP-2 + GPT-4) & Feature (CLIP) & 0.88 & 0.99 & 0.75 & 0.86 & 0.61 & \textbf{0.80} \\
\midrule
CCDiff & Caption (BLIP-2 + CLIP) & Inverse-CCA (LK) & \textbf{0.96} & 0.99 & \textbf{0.76} & 0.86 & \textbf{0.70} & 0.79 \\
CCDiff & Caption (BLIP-2 + CLIP) & Inverse-CCA (PK) & 0.89 & 0.98 & 0.68 & 0.82 & 0.60 & 0.75 \\
CCDiff & Caption (BLIP-2 + CLIP) & Inverse-CCA (GK) & 0.94 & 0.99 & 0.74 & 0.80 & 0.62 & 0.73 \\
\bottomrule
\end{tabular}%
}
\end{table*}

\section{Experiments}
\subsection{Experimental Settings}
\label{sec:Experimental Settings}

\paragraph{Datasets} We evaluated our method primarily on the VisDiffBench~\citep{VisDiff} benchmark, which consists of 187 paired image sets, each annotated with a ground-truth natural language difference. 
The core of the benchmark is the \textbf{PairedImageSets} collection, which consists of 150 carefully curated image-set pairs designed to cover a wide-spectrum of real-world differences. 
These pairs are categorized into three difficulty levels (50 pairs each): \textbf{Easy} (apparent differences, e.g., ``dogs playing in a park'' vs.\ ``cats playing in a park''), \textbf{Medium} (fine-grained differences, e.g., ``SUVs on the road'' vs.\ ``Sedans on the road''), and \textbf{Hard} (subtle differences, e.g., ``People practicing yoga in a mountainous setting'' vs.\ ``People meditating in a mountainous setting''). Figure~\ref{fig:examples} provides qualitative examples from the Easy, Medium, and Hard splits of VisDiffBench. 


\paragraph{Implementation Details} For image and text embeddings, we use CLIP with the ``ViT-bigG-14'' backbone. The candidate concept pool is constructed  using BLIP-2~\citep{li2023blip2bootstrappinglanguageimagepretraining} by default (though the framework is model-agnostic): for each pair $(\mathcal{D}_A, \mathcal{D}_B)$,  we sample 20 images per set across three rounds (60 per set, 120 total), generating  one caption per image with the prompt \textit{``Describe this image in detail,''}  yielding up to 120 candidate concepts per pair. For candidate concept selection (Section~\ref{subsec:candidate-concept-selection}), we select the top-$k=20$ concepts by average similarity. The final \textbf{CCDiff Score} uses a weighting parameter $\alpha = 0.3$, empirically determined to balance distinctiveness and representativeness. Table~\ref{tab:alpha_sensitivity} in Appendix~\ref{app:ablation_study} shows a broad performance plateau across the tested settings spanning $\alpha = 0.3$ to $1.0$, and we use $\alpha = 0.3$ unchanged across VisDiffBench, MetaShift, MIMIC-CXR, and BREEDS without per-dataset tuning. All experiments were conducted on a single NVIDIA GeForce RTX 3090 (24GB).

\paragraph{Evaluation} To evaluate the performance in VisDiffBench, we follow the VisDiff~\citep{VisDiff} evaluation methodology. Given a ranked list of different descriptions produced by CCDiff for a pair ($\mathcal{D}_A, \mathcal{D}_B$), we use a GPT-4-based evaluator to compute the semantic similarity between each predicted description and the ground-truth difference. The evaluator assigns a score of 0 (no match), 0.5 (partial match), or 1 (perfect match). This automated metric has been shown to align well with human judgment, exhibiting a Pearson correlation of 0.80 with human annotators~\citep{VisDiff}, consistent with prior findings that large language models can reliably approximate human evaluation~\citep{dubois2024alpacafarmsimulationframeworkmethods, zheng2023judgingllmasajudgemtbenchchatbot}.

\subsection{Results on VisDiffBench Dataset}
\label{sec:Results on VisDiffBench Dataset}
As shown in Table~\ref{tab:visdiffbench}, the linear-kernel variant of CCDiff achieves 96\% Acc@1 and 99\% Acc@5 on the Easy set, 76\% Acc@1 and 86\% Acc@5 on the Medium set, and 70\% Acc@1 and 79\% Acc@5 on the Hard set, surpassing the best VisDiff configuration (Image (GPT-4V) with CLIP ranker) on Acc@1 across all difficulty levels while achieving comparable Acc@5. Figure~\ref{fig:examples} provides qualitative illustrations of these results across difficulty levels.

Notably, CCDiff achieves this performance without relying on LLM inference during core difference discovery, unlike prior LLM-based approaches. The candidate concepts can come from any source, though in our experiments we use BLIP-2 captions, they could equally come from existing vocabularies, or curated word lists (as discussed in section~\ref{subsec:candidate-concept-generation}). We further analyze the sensitivity of CCDiff to the choice of captioning model in Appendix~\ref{app:captioner_sensitivity}, showing that while BLIP-2 achieves the best performance, lighter captioning models also yield reasonable results. More importantly, once these concepts are embedded via CLIP, CCDiff performs all subsequent operations (candidate concept selection, inverse‑CCA, and scoring-ranking) entirely in the embedding space, without any LLM API calls. While VisDiff requires multiple LLM inferences for proposing and discovering candidate differences, CCDiff operates entirely in CLIP embedding space, making it more efficient and scalable for real-world applications.

Additional qualitative examples across all difficulty levels are provided in Appendix~\ref{app:additional_qualitative}. We further compare CCDiff against naive VLM baselines that directly prompt vision-language models without a structured pipeline. These approaches consistently underperform compared to structured pipelines such as CCDiff across all difficulty levels (see Appendix~\ref{app:naive_vlm_baselines}). Additional ablation studies, including CCA kernel choice, ranker ablation, and modulo-pairing stability, are provided in Appendix~\ref{app:ablation_study}.

To further assess the stability and reliability of the reported results, we provide confidence intervals, paired significance tests, and additional evaluator-reliability details in Appendix~\ref{app:statistical_analysis}. We also analyze candidate-pool coverage, oracle performance, and the remaining ranking gap in Appendix~\ref{app:candidate_pool_analysis}.

\paragraph{Diagnostic Baselines} To isolate the contribution of inverse-CCA, we compare against CLIP-only, mean-similarity-difference, and centroid-difference rankers using the same candidate pool and CLIP features. CCDiff matches or outperforms all three rankers across every split, with the largest gain on Hard, where it achieves 0.70 Acc@1 compared to 0.34, 0.56, and 0.56, respectively (Table~\ref{tab:matched_pool_ranker_ablation} in Appendix~\ref{app:ablation_study}). Under the same controlled setup, inverse-CCA also outperforms most-correlated CCA, PLS, and PCA variants on all splits, achieving a Hard Acc@1 of 0.70 compared with 0.19, 0.53, and 0.50, respectively, as shown in Table~\ref{tab:inverse_cca_variant_ablation} in Appendix~\ref{app:ablation_study}.

\subsection{Computational Efficiency}
\label{sec:Computational Efficiency}
CCDiff is substantially more computationally efficient than VisDiff-style pipelines while surpassing it on Acc@1 across all difficulty levels (Tables~\ref{tab:visdiffbench}, \ref{tab:metashift} and~\ref{tab:mimic_results}). As shown in Table~\ref{tab:efficiency}, CCDiff achieves more than $2\times$ speedup (48.6s vs.\ 108.2s) by avoiding iterative LLM-based proposals during core difference discovery, and incurs zero LLM token usage compared to 3,369 tokens per run for VisDiff (roughly 3,000 prompt and 300 completion tokens), amounting to nearly 0.5 million tokens across 150 set pairs. Beyond speed, reducing reliance on API-based LLM calls during core difference discovery also addresses practical concerns around cost and data privacy, making CCDiff particularly suitable for resource-constrained or privacy-sensitive deployments. Both methods have comparable GPU memory usage, with only minor overhead from CCA computation. Storage requirements are identical when using BLIP-2; domain-specific knowledge banks are assumed pre-existing, adding no additional overhead. Furthermore, CCDiff is more interpretable, as it operates entirely via explicit embedding-space operations, enabling fully reproducible, local, and offline analysis without reliance on closed LLM or VLM APIs. This efficiency advantage becomes increasingly pronounced as the number of image-set pairs grows, as VisDiff's cost scales with per-pair LLM inference while CCDiff does not. A stage-level breakdown separating shared candidate generation and external evaluation from core difference discovery and ranking is provided in Appendix~\ref{app:stage_level_efficiency}.

\begin{table}[t]
\caption{Computational efficiency comparison between VisDiff and CCDiff on VisDiffBench, including runtime, LLM token usage, and GPU memory usage.}
\label{tab:efficiency}
\centering
\setlength{\tabcolsep}{3pt}
\begin{small}
\makebox[\columnwidth][c]{%
\begin{tabular}{lcccccc}
\toprule
Method & Runtime (s) & Prompt Tokens & Completion Tokens & Peak GPU Memory (GB) & Total Peak Memory (GB) \\
\midrule
VisDiff & 108.2 & 3114.1 & 255.4 & \textbf{13.0} & \textbf{22.0} \\
CCDiff  & \textbf{48.6} & \textbf{0} & \textbf{0} & 13.5 & 22.5 \\
\bottomrule
\end{tabular}}
\end{small}
\vspace{-3mm}
\end{table}

\subsection{Evaluation on MetaShift}
\label{sec:metashift}

To further evaluate generalization beyond VisDiffBench, we conduct experiments on MetaShift~\citep{liang2022metashiftdatasetdatasetsevaluating}, a large-scale and diverse collection of 1,379 paired image sets constructed from Visual Genome, representing a $7\times$--$8\times$ increase in scale over VisDiffBench. As shown in Table~\ref{tab:metashift}, CCDiff outperforms VisDiff on Acc@1 by approximately 33\% relatively (0.32 vs.\ 0.24) while achieving equal Acc@5 (0.46), despite the increased scale and noise. The lower absolute performance of both methods reflects the weaker semantic separation and higher noise inherent to MetaShift~\citep{VisDiff}, making the task inherently more challenging than VisDiffBench, yet CCDiff's relative gain demonstrates that it generalizes to larger and less curated settings. Additional dataset preparation and implementation details, together with further qualitative examples, are provided in Appendix~\ref{app:metashift}.

\begin{table}[t]
\caption{Evaluation on MetaShift (1,379 paired sets, 100 images per set).}
\label{tab:metashift}
\centering
\setlength{\tabcolsep}{3pt}
\begin{small}
\makebox[\columnwidth][c]{%
\begin{tabular}{lcc}
\toprule
Method & Acc@1 & Acc@5 \\
\midrule
VisDiff & 0.24 & 0.46 \\
CCDiff  & \textbf{0.32} & 0.46 \\
\bottomrule
\end{tabular}}
\end{small}
\vspace{-3mm}
\end{table}

\subsection{Medical Imaging Evaluation on MIMIC-CXR}
\label{sec:Medical Imaging Evaluation on MIMIC-CXR}

To validate CCDiff's applicability in real-world critical domains, we evaluate on MIMIC-CXR~\citep{johnson2019mimiccxrjpglargepubliclyavailable}, a chest X-ray dataset requiring precise, interpretable difference explanations under computational constraints. From a publicly available subset of approximately 30,000 images, we construct 30 paired sets (10 easy, 10 medium, 10 hard) across 24 clinically meaningful radiological categories. As shown in Table~\ref{tab:mimic_results}, CCDiff outperforms VisDiff across all difficulty splits, achieving Acc@1 scores of 73\%, 68\%, and 42\% on Easy, Medium, and Hard, respectively, compared to 59\%, 55\%, and 39\% for VisDiff. CCDiff's stronger performance can be attributed to its robustness to noisy or imperfect captions, which are common in specialized domains. Unlike VisDiff, which relies purely on language understanding and is thus sensitive to caption quality, CCDiff incorporates image–text cross-set correlations during both discovery and ranking, ensuring that extracted differences reflect the underlying image distributions rather than caption artifacts alone. Full dataset-construction details and additional qualitative examples are provided in Appendix~\ref{app:mimic}.

\begin{table}[t]
\small
\caption{Acc@1 performance comparison on MIMIC-CXR paired sets across difficulty levels. Both methods use the same domain-adapted CXR-CLIP and fine-tuned BLIP models.}
\label{tab:mimic_results}
\centering
\begin{tabular}{lccc}
\toprule
Method & Easy & Medium & Hard \\
\midrule
VisDiff & 0.59 & 0.55 & 0.39 \\
CCDiff & \textbf{0.73} & \textbf{0.68} & \textbf{0.42} \\
\bottomrule
\end{tabular}
\vspace{-3mm}
\end{table}

\subsection{Real-World Applications}
\label{sec:applications}
To demonstrate that CCDiff generalizes beyond benchmarks, we reproduce 
three representative application scenarios from VisDiff~\citep{VisDiff}: 
analyzing model failure modes (\S\ref{sec:resnet}), characterizing 
generative model differences (\S\ref{sec:diffusion}), and understanding 
image memorability (\S\ref{sec:memorability}).

\subsubsection{Finding Failure Modes of ResNet}
\label{sec:resnet}
Following VisDiff~\citep{VisDiff}, we contrast ImageNet images misclassified by 
\emph{both} ResNet-50 and ResNet-101~\citep{he2016deep} ($\mathcal{D}_A$) 
against correctly classified images ($\mathcal{D}_B$). CCDiff recovers 
the \emph{human presence} signal reported by VisDiff, and additionally 
surfaces a previously unreported failure mode: \emph{scene clutter}. 
Quantitative validation confirms that both factors correlate with 
consistent accuracy drops across ResNet-50, ResNet-101, and their 
ensemble, with the clutter effect larger than the human-presence effect 
(7.4\% vs.\ 2.9\% for ResNet-50). Full details are provided in 
Appendix~\ref{app:resnet}.

\subsubsection{Comparing Versions of Stable Diffusion}
\label{sec:diffusion}
Following VisDiff~\citep{VisDiff}, we compare StableDiffusionV1 (SDv1) and 
StableDiffusionV2 (SDv2), proposing differences on 1{,}634 
PartiPrompts~\citep{yu2022parti} images and validating on 10{,}000 unseen 
DiffusionDB~\citep{wang2022diffusiondb} images. CCDiff's top hypotheses: ``strong color contrast'', ``vibrant colors'', ``framed artworks'', 
and ``single centered subjects'', are consistent with VisDiff's 
findings, while additionally surfacing ``single centered subjects'' as a 
novel structural difference not reported by VisDiff. Quantitative 
validation confirms that SDv2 produces higher saturation and more white 
borders than SDv1, and these differences generalize to unseen prompts. 
Full details are provided in Appendix~\ref{app:diffusion}.

\subsubsection{Describing Memorability in Images}
\label{sec:memorability}
Following VisDiff~\citep{VisDiff}, we apply CCDiff to the LaMem 
dataset~\citep{ICCV15_Khosla}, dividing images into the most 
memorable 25th percentile ($\mathcal{D}_A$) and the least memorable 25th 
percentile ($\mathcal{D}_B$). CCDiff recovers the broad categories 
reported by VisDiff (human presence, close-up views, humorous settings) 
while providing finer-grained characterization: memorable images are 
associated with close-up, attention-grabbing foregrounds, while 
forgettable images are dominated by low-saliency, background-dominant 
scenes. Using CLIP to classify each LaMem test image against the 
top-25 CCDiff-derived descriptions, CCDiff achieves a classification 
accuracy of 87.06\%, compared to 89.8\% reported by VisDiff~\citep{VisDiff}. Full details are provided in Appendix~\ref{app:memorability}.

\subsection{Evaluation on BREEDS}
\label{sec:breeds}

To further evaluate CCDiff, we construct 50 paired image sets from sibling ImageNet superclasses in BREEDS~\citep{santurkar2021breeds}, with 100 images per set. As shown in Table~\ref{tab:breeds}, CCDiff achieves 0.73 Acc@1 and 0.92 Acc@5, performing on par with VisDiff (0.76 and 0.91, respectively), while avoiding LLM inference during core difference discovery, with full dataset construction and evaluation details provided in Appendix~\ref{app:breeds}.

\subsection{Evaluation on Abstract Visual Differences}
\label{sec:abstract_differences}

Beyond semantic differences, CCDiff can also identify abstract texture differences. We further evaluate CCDiff on DTD~\citep{cimpoi2014describingtextures}, constructing 50 paired sets of distinct texture categories with 100 images per set and using a texture vocabulary as the candidate concept pool. As shown in Table~\ref{tab:dtd}, CCDiff identifies the distinctive texture with high accuracy, reaching up to 0.89 Acc@1 and 0.99 Acc@5. Full experimental details, qualitative examples, and the limitation for low-level image distortions are provided in Appendix~\ref{app:abstract_differences}.

\section{Limitations}
\label{sec:Limitations}
CCDiff’s effectiveness is inherently constrained by the coverage and quality of its candidate concept pool. Because differences are identified only within this fixed set of textual concepts, the method cannot account for semantic distinctions absent from the concept pool. 
This design trades expressive flexibility for efficiency, enabling scalability with significantly reduced LLM dependence, while bounding the space of discoverable differences. In practice, achieving accurate and nuanced differences therefore requires careful selection of the concept source, such as domain-specific lexicons or lightweight captioning models.

\section{Conclusion}
\label{sec:Conclusion}
This paper presents CCDiff, a lightweight framework for set-difference captioning that leverages inverse canonical correlation analysis to explain differences between two image sets. CCDiff addresses the key limitation of prior frameworks that rely on large language models to identify and propose dataset-level differences by operating directly on CLIP embeddings, significantly reducing LLM dependence during core difference discovery. Extensive experiments across multiple datasets demonstrate that CCDiff is both robust and competitive. In benchmarks such as VisDiffBench, MetaShift, and MIMIC-CXR, CCDiff matches or exceeds prior LLM-dependent methods while being substantially more efficient and scalable.


\begin{ack}
This work was supported in part by U.S. NIH grant R35GM158094. The authors declare no competing interests.
\end{ack}

\bibliography{main}

\begin{thebibliography}{80}
\providecommand{\natexlab}[1]{#1}
\providecommand{\url}[1]{\texttt{#1}}
\expandafter\ifx\csname urlstyle\endcsname\relax
  \providecommand{\doi}[1]{doi: #1}\else
  \providecommand{\doi}{doi: \begingroup \urlstyle{rm}\Url}\fi

\bibitem[Akaho(2007)]{akaho2007kernelmethodcanonicalcorrelation}
Shotaro Akaho.
\newblock A kernel method for canonical correlation analysis, 2007.
\newblock URL \url{https://arxiv.org/abs/cs/0609071}.

\bibitem[Alayrac et~al.(2022)Alayrac, Donahue, Luc, Miech, Barr, Hasson, Lenc,
  Mensch, Millican, Reynolds, Ring, Rutherford, Cabi, Han, Gong, Samangooei,
  Monteiro, Menick, Borgeaud, Brock, Nematzadeh, Sharifzadeh, Binkowski,
  Barreira, Vinyals, Zisserman, and
  Simonyan]{alayrac2022flamingovisuallanguagemodel}
Jean-Baptiste Alayrac, Jeff Donahue, Pauline Luc, Antoine Miech, Iain Barr,
  Yana Hasson, Karel Lenc, Arthur Mensch, Katie Millican, Malcolm Reynolds,
  Roman Ring, Eliza Rutherford, Serkan Cabi, Tengda Han, Zhitao Gong, Sina
  Samangooei, Marianne Monteiro, Jacob Menick, Sebastian Borgeaud, Andrew
  Brock, Aida Nematzadeh, Sahand Sharifzadeh, Mikolaj Binkowski, Ricardo
  Barreira, Oriol Vinyals, Andrew Zisserman, and Karen Simonyan.
\newblock Flamingo: a visual language model for few-shot learning, 2022.
\newblock URL \url{https://arxiv.org/abs/2204.14198}.

\bibitem[Alcorn et~al.(2019)Alcorn, Li, Gong, Wang, Mai, Ku, and
  Nguyen]{alcorn2019strikewithposeneural}
Michael~A. Alcorn, Qi~Li, Zhitao Gong, Chengfei Wang, Long Mai, Wei-Shinn Ku,
  and Anh Nguyen.
\newblock Strike (with) a pose: Neural networks are easily fooled by strange
  poses of familiar objects, 2019.
\newblock URL \url{https://arxiv.org/abs/1811.11553}.

\bibitem[Andrew et~al.(2013)Andrew, Arora, Bilmes, and
  Livescu]{pmlr-v28-andrew13}
Galen Andrew, Raman Arora, Jeff Bilmes, and Karen Livescu.
\newblock Deep canonical correlation analysis.
\newblock In Sanjoy Dasgupta and David McAllester, editors, \emph{Proceedings
  of the 30th International Conference on Machine Learning}, volume~28 of
  \emph{Proceedings of Machine Learning Research}, pages 1247--1255, Atlanta,
  Georgia, USA, 17--19 Jun 2013. PMLR.
\newblock URL \url{https://proceedings.mlr.press/v28/andrew13.html}.

\bibitem[Bach and Jordan(2003)]{Bach2003KernelIC}
Francis~R. Bach and Michael~I. Jordan.
\newblock Kernel independent component analysis.
\newblock \emph{2003 IEEE International Conference on Acoustics, Speech, and
  Signal Processing, 2003. Proceedings. (ICASSP '03).}, 4:\penalty0 IV--876,
  2003.
\newblock URL \url{https://api.semanticscholar.org/CorpusID:7691428}.

\bibitem[Carion et~al.(2020)Carion, Massa, Synnaeve, Usunier, Kirillov, and
  Zagoruyko]{carion2020detr}
Nicolas Carion, Francisco Massa, Gabriel Synnaeve, Nicolas Usunier, Alexander
  Kirillov, and Sergey Zagoruyko.
\newblock End-to-end object detection with transformers.
\newblock In \emph{Computer Vision -- ECCV 2020}, pages 213--229. Springer
  International Publishing, 2020.

\bibitem[Cascarano et~al.(2023)Cascarano, Mur-Petit,
  Hern\'{a}ndez-Gonz\'{a}lez, Camacho, de~Toro~Eadie, Gkontra, Chadeau-Hyam,
  Vitri\`{a}, and Lekadir]{10.1007/s10462-023-10561-w}
Anna Cascarano, Jordi Mur-Petit, Jer\'{o}nimo Hern\'{a}ndez-Gonz\'{a}lez,
  Marina Camacho, Nina de~Toro~Eadie, Polyxeni Gkontra, Marc Chadeau-Hyam,
  Jordi Vitri\`{a}, and Karim Lekadir.
\newblock Machine and deep learning for longitudinal biomedical data: a review
  of methods and applications.
\newblock \emph{Artif. Intell. Rev.}, 56\penalty0 (Suppl 2):\penalty0
  1711–1771, August 2023.
\newblock ISSN 0269-2821.
\newblock \doi{10.1007/s10462-023-10561-w}.
\newblock URL \url{https://doi.org/10.1007/s10462-023-10561-w}.

\bibitem[Chang and Ghamisi(2023)]{Chang_2023}
Shizhen Chang and Pedram Ghamisi.
\newblock Changes to captions: An attentive network for remote sensing change
  captioning.
\newblock \emph{IEEE Transactions on Image Processing}, 32:\penalty0
  6047–6060, 2023.
\newblock ISSN 1941-0042.
\newblock \doi{10.1109/tip.2023.3328224}.
\newblock URL \url{http://dx.doi.org/10.1109/TIP.2023.3328224}.

\bibitem[Chung et~al.(2019)Chung, Kraska, Polyzotis, Tae, and
  Whang]{chung2019automateddataslicingmodel}
Yeounoh Chung, Tim Kraska, Neoklis Polyzotis, Ki~Hyun Tae, and Steven~Euijong
  Whang.
\newblock Automated data slicing for model validation:a big data - ai
  integration approach, 2019.
\newblock URL \url{https://arxiv.org/abs/1807.06068}.

\bibitem[Cimpoi et~al.(2014)Cimpoi, Maji, Kokkinos, Mohamed, and
  Vedaldi]{cimpoi2014describingtextures}
Mircea Cimpoi, Subhransu Maji, Iasonas Kokkinos, Sammy Mohamed, and Andrea
  Vedaldi.
\newblock Describing textures in the wild.
\newblock In \emph{Proceedings of the IEEE Conference on Computer Vision and
  Pattern Recognition}, pages 3606--3613, 2014.
\newblock URL
  \url{https://openaccess.thecvf.com/content_cvpr_2014/html/Cimpoi_Describing_Textures_in_2014_CVPR_paper.html}.

\bibitem[d'Eon et~al.(2021)d'Eon, d'Eon, Wright, and
  Leyton-Brown]{deon2021spotlightgeneralmethoddiscovering}
Greg d'Eon, Jason d'Eon, James~R. Wright, and Kevin Leyton-Brown.
\newblock The spotlight: A general method for discovering systematic errors in
  deep learning models, 2021.
\newblock URL \url{https://arxiv.org/abs/2107.00758}.

\bibitem[Dubois et~al.(2024)Dubois, Li, Taori, Zhang, Gulrajani, Ba, Guestrin,
  Liang, and Hashimoto]{dubois2024alpacafarmsimulationframeworkmethods}
Yann Dubois, Xuechen Li, Rohan Taori, Tianyi Zhang, Ishaan Gulrajani, Jimmy Ba,
  Carlos Guestrin, Percy Liang, and Tatsunori~B. Hashimoto.
\newblock Alpacafarm: A simulation framework for methods that learn from human
  feedback, 2024.
\newblock URL \url{https://arxiv.org/abs/2305.14387}.

\bibitem[Dunlap et~al.(2024)Dunlap, Zhang, Wang, Zhong, Darrell, Steinhardt,
  Gonzalez, and Yeung-Levy]{VisDiff}
Lisa Dunlap, Yuhui Zhang, Xiaohan Wang, Ruiqi Zhong, Trevor Darrell, Jacob
  Steinhardt, Joseph~E. Gonzalez, and Serena Yeung-Levy.
\newblock Describing differences in image sets with natural language.
\newblock In \emph{Conference on Computer Vision and Pattern Recognition
  (CVPR)}, 2024.

\bibitem[Erickson et~al.(2017)Erickson, Korfiatis, Akkus, and
  Kline]{Erickson2017-oj}
Bradley~J Erickson, Panagiotis Korfiatis, Zeynettin Akkus, and Timothy~L Kline.
\newblock Machine learning for medical imaging.
\newblock \emph{Radiographics}, 37\penalty0 (2):\penalty0 505--515, March 2017.

\bibitem[Esmaeilpour et~al.(2022)Esmaeilpour, Liu, Robertson, and
  Shu]{Esmaeilpour_2022}
Sepideh Esmaeilpour, Bing Liu, Eric Robertson, and Lei Shu.
\newblock Zero-shot out-of-distribution detection based on the pre-trained
  model clip.
\newblock \emph{Proceedings of the AAAI Conference on Artificial Intelligence},
  36\penalty0 (6):\penalty0 6568–6576, June 2022.
\newblock ISSN 2159-5399.
\newblock \doi{10.1609/aaai.v36i6.20610}.
\newblock URL \url{http://dx.doi.org/10.1609/aaai.v36i6.20610}.

\bibitem[Eyuboglu et~al.(2022)Eyuboglu, Varma, Saab, Delbrouck, Lee-Messer,
  Dunnmon, Zou, and R'e]{Eyuboglu2022DominoDS}
Sabri Eyuboglu, Maya Varma, Khaled~Kamal Saab, Jean-Benoit Delbrouck,
  Christopher Lee-Messer, Jared~A. Dunnmon, James~Y. Zou, and Christopher R'e.
\newblock Domino: Discovering systematic errors with cross-modal embeddings.
\newblock \emph{ArXiv}, abs/2203.14960, 2022.
\newblock URL \url{https://api.semanticscholar.org/CorpusID:247779010}.

\bibitem[Fukumizu et~al.(2007)Fukumizu, Bach, and
  Gretton]{10.5555/1248659.1248673}
Kenji Fukumizu, Francis~R. Bach, and Arthur Gretton.
\newblock Statistical consistency of kernel canonical correlation analysis.
\newblock \emph{J. Mach. Learn. Res.}, 8:\penalty0 361–383, May 2007.
\newblock ISSN 1532-4435.

\bibitem[Golub and Zha(1995)]{10.1007/978-1-4612-4228-4_3}
Gene~H. Golub and Hongyuan Zha.
\newblock The canonical correlations of matrix pairs and their numerical
  computation.
\newblock In Adam Bojanczyk and George Cybenko, editors, \emph{Linear Algebra
  for Signal Processing}, pages 27--49, New York, NY, 1995. Springer New York.
\newblock ISBN 978-1-4612-4228-4.

\bibitem[He et~al.(2016)He, Zhang, Ren, and Sun]{he2016deep}
Kaiming He, Xiangyu Zhang, Shaoqing Ren, and Jian Sun.
\newblock Deep residual learning for image recognition.
\newblock In \emph{Proceedings of the IEEE Conference on Computer Vision and
  Pattern Recognition (CVPR)}, June 2016.

\bibitem[Heij and Roorda(1991)]{b1ef434def3447f68b390e1f70458f53}
Christiaan Heij and \{B (Berend)\} Roorda.
\newblock A modified canonical correlation approach to approximate state space
  modelling.
\newblock In \emph{Proceedings of the 30-th Conference on Decision and Control,
  IEEE}, pages 1343--1348, 1991.

\bibitem[Hendrycks and
  Gimpel(2018)]{hendrycks2018baselinedetectingmisclassifiedoutofdistribution}
Dan Hendrycks and Kevin Gimpel.
\newblock A baseline for detecting misclassified and out-of-distribution
  examples in neural networks, 2018.
\newblock URL \url{https://arxiv.org/abs/1610.02136}.

\bibitem[Hernandez et~al.(2022)Hernandez, Schwettmann, Bau, Bagashvili,
  Torralba, and Andreas]{hernandez2022naturallanguagedescriptionsdeep}
Evan Hernandez, Sarah Schwettmann, David Bau, Teona Bagashvili, Antonio
  Torralba, and Jacob Andreas.
\newblock Natural language descriptions of deep visual features, 2022.
\newblock URL \url{https://arxiv.org/abs/2201.11114}.

\bibitem[HOTELLING(1936)]{10.1093/biomet/28.3-4.321}
HAROLD HOTELLING.
\newblock Relations between two sets of variates*.
\newblock \emph{Biometrika}, 28\penalty0 (3-4):\penalty0 321--377, 12 1936.
\newblock ISSN 0006-3444.
\newblock \doi{10.1093/biomet/28.3-4.321}.
\newblock URL \url{https://doi.org/10.1093/biomet/28.3-4.321}.

\bibitem[Hu et~al.(2025)Hu, Guo, Yue, Zhao, Xue, and
  Liu]{hu2025onediffgeneralistmodelimage}
Erdong Hu, Longteng Guo, Tongtian Yue, Zijia Zhao, Shuning Xue, and Jing Liu.
\newblock Onediff: A generalist model for image difference captioning, 2025.
\newblock URL \url{https://arxiv.org/abs/2407.05645}.

\bibitem[Hu et~al.(2023)Hu, Gu, An, Zhang, Liu, Kobayashi, Harada, Summers, and
  Zhu]{Hu_2023}
Xinyue Hu, Lin Gu, Qiyuan An, Mengliang Zhang, Liangchen Liu, Kazuma Kobayashi,
  Tatsuya Harada, Ronald~M. Summers, and Yingying Zhu.
\newblock Expert knowledge-aware image difference graph representation learning
  for difference-aware medical visual question answering.
\newblock In \emph{Proceedings of the 29th ACM SIGKDD Conference on Knowledge
  Discovery and Data Mining}, KDD ’23, page 4156–4165. ACM, August 2023.
\newblock \doi{10.1145/3580305.3599819}.
\newblock URL \url{http://dx.doi.org/10.1145/3580305.3599819}.

\bibitem[Jain et~al.(2022)Jain, Lawrence, Moitra, and
  Madry]{jain2022distillingmodelfailuresdirections}
Saachi Jain, Hannah Lawrence, Ankur Moitra, and Aleksander Madry.
\newblock Distilling model failures as directions in latent space, 2022.
\newblock URL \url{https://arxiv.org/abs/2206.14754}.

\bibitem[Janai et~al.(2021)Janai, Güney, Behl, and
  Geiger]{janai2021computervisionautonomousvehicles}
Joel Janai, Fatma Güney, Aseem Behl, and Andreas Geiger.
\newblock Computer vision for autonomous vehicles: Problems, datasets and state
  of the art, 2021.
\newblock URL \url{https://arxiv.org/abs/1704.05519}.

\bibitem[Jhamtani and
  Berg-Kirkpatrick(2018)]{jhamtani2018learningdifferencespairssimilar}
Harsh Jhamtani and Taylor Berg-Kirkpatrick.
\newblock Learning to describe differences between pairs of similar images,
  2018.
\newblock URL \url{https://arxiv.org/abs/1808.10584}.

\bibitem[Johnson et~al.(2019{\natexlab{a}})Johnson, Pollard, Berkowitz,
  Greenbaum, Lungren, Deng, Mark, and Horng]{Johnson2019}
Alistair E.~W. Johnson, Tom~J. Pollard, Seth~J. Berkowitz, Nathaniel~R.
  Greenbaum, Matthew~P. Lungren, Chih-ying Deng, Roger~G. Mark, and Steven
  Horng.
\newblock Mimic-cxr, a de-identified publicly available database of chest
  radiographs with free-text reports.
\newblock \emph{Scientific Data}, 6\penalty0 (1):\penalty0 317, Dec
  2019{\natexlab{a}}.
\newblock ISSN 2052-4463.
\newblock \doi{10.1038/s41597-019-0322-0}.
\newblock URL \url{https://doi.org/10.1038/s41597-019-0322-0}.

\bibitem[Johnson et~al.(2019{\natexlab{b}})Johnson, Pollard, Greenbaum,
  Lungren, ying Deng, Peng, Lu, Mark, Berkowitz, and
  Horng]{johnson2019mimiccxrjpglargepubliclyavailable}
Alistair E.~W. Johnson, Tom~J. Pollard, Nathaniel~R. Greenbaum, Matthew~P.
  Lungren, Chih ying Deng, Yifan Peng, Zhiyong Lu, Roger~G. Mark, Seth~J.
  Berkowitz, and Steven Horng.
\newblock Mimic-cxr-jpg, a large publicly available database of labeled chest
  radiographs, 2019{\natexlab{b}}.
\newblock URL \url{https://arxiv.org/abs/1901.07042}.

\bibitem[Jumper et~al.(2021)Jumper, Evans, Pritzel, Green, Figurnov,
  Ronneberger, Tunyasuvunakool, Bates, Žídek, Potapenko, Bridgland, Meyer,
  Kohl, Ballard, Cowie, Romera-Paredes, Nikolov, Jain, Adler, and
  Hassabis]{article}
John Jumper, Richard Evans, Alexander Pritzel, Tim Green, Michael Figurnov,
  Olaf Ronneberger, Kathryn Tunyasuvunakool, Russ Bates, Augustin Žídek, Anna
  Potapenko, Alex Bridgland, Clemens Meyer, Simon Kohl, Andrew Ballard, Andrew
  Cowie, Bernardino Romera-Paredes, Stanislav Nikolov, Rishub Jain, Jonas
  Adler, and Demis Hassabis.
\newblock Highly accurate protein structure prediction with alphafold.
\newblock \emph{Nature}, 596:\penalty0 583--589, 07 2021.
\newblock \doi{10.1038/s41586-021-03819-2}.

\bibitem[Khosla et~al.(2015)Khosla, Raju, Torralba, and Oliva]{ICCV15_Khosla}
Aditya Khosla, Akhil~S. Raju, Antonio Torralba, and Aude Oliva.
\newblock Understanding and predicting image memorability at a large scale.
\newblock In \emph{International Conference on Computer Vision (ICCV)}, 2015.

\bibitem[Kim et~al.(2021)Kim, Kim, Lee, Park, and
  Kim]{DBLP:conf/iccv/KimKLPK21}
Hoeseong Kim, Jongseok Kim, Hyungseok Lee, Hyunsung Park, and Gunhee Kim.
\newblock Viewpoint-agnostic change captioning with cycle consistency.
\newblock In \emph{2021 {IEEE/CVF} International Conference on Computer Vision,
  {ICCV} 2021, Montreal, QC, Canada, October 10-17, 2021}, pages 2075--2084.
  {IEEE}, 2021.
\newblock \doi{10.1109/ICCV48922.2021.00210}.
\newblock URL \url{https://doi.org/10.1109/ICCV48922.2021.00210}.

\bibitem[Koh et~al.(2021)Koh, Sagawa, Marklund, Xie, Zhang, Balsubramani, Hu,
  Yasunaga, Phillips, Gao, Lee, David, Stavness, Guo, Earnshaw, Haque, Beery,
  Leskovec, Kundaje, Pierson, Levine, Finn, and
  Liang]{koh2021wildsbenchmarkinthewilddistribution}
Pang~Wei Koh, Shiori Sagawa, Henrik Marklund, Sang~Michael Xie, Marvin Zhang,
  Akshay Balsubramani, Weihua Hu, Michihiro Yasunaga, Richard~Lanas Phillips,
  Irena Gao, Tony Lee, Etienne David, Ian Stavness, Wei Guo, Berton~A.
  Earnshaw, Imran~S. Haque, Sara Beery, Jure Leskovec, Anshul Kundaje, Emma
  Pierson, Sergey Levine, Chelsea Finn, and Percy Liang.
\newblock Wilds: A benchmark of in-the-wild distribution shifts, 2021.
\newblock URL \url{https://arxiv.org/abs/2012.07421}.

\bibitem[Li et~al.(2023{\natexlab{a}})Li, Zhang, Chen, Wang, Pu, Yang, Li, and
  Liu]{li2023mimicitmultimodalincontextinstruction}
Bo~Li, Yuanhan Zhang, Liangyu Chen, Jinghao Wang, Fanyi Pu, Jingkang Yang,
  Chunyuan Li, and Ziwei Liu.
\newblock Mimic-it: Multi-modal in-context instruction tuning,
  2023{\natexlab{a}}.
\newblock URL \url{https://arxiv.org/abs/2306.05425}.

\bibitem[Li et~al.(2025{\natexlab{a}})Li, Zhang, Chen, Wang, Pu, Cahyono, Yang,
  and Liu]{li2025ottermultimodalmodelincontext}
Bo~Li, Yuanhan Zhang, Liangyu Chen, Jinghao Wang, Fanyi Pu, Joshua~Adrian
  Cahyono, Jingkang Yang, and Ziwei Liu.
\newblock Otter: A multi-modal model with in-context instruction tuning,
  2025{\natexlab{a}}.
\newblock URL \url{https://arxiv.org/abs/2305.03726}.

\bibitem[Li et~al.(2025{\natexlab{b}})Li, Jiang, Chen, Lin, Tang, Ge, and
  Zhang]{Li_2025_ICCV}
Jinglun Li, Kaixun Jiang, Zhaoyu Chen, Bo~Lin, Yao Tang, Weifeng Ge, and
  Wenqiang Zhang.
\newblock Synthesizing near-boundary ood samples for out-of-distribution
  detection.
\newblock In \emph{Proceedings of the IEEE/CVF International Conference on
  Computer Vision (ICCV)}, pages 4496--4506, October 2025{\natexlab{b}}.

\bibitem[Li et~al.(2023{\natexlab{b}})Li, Li, Savarese, and
  Hoi]{li2023blip2bootstrappinglanguageimagepretraining}
Junnan Li, Dongxu Li, Silvio Savarese, and Steven Hoi.
\newblock Blip-2: Bootstrapping language-image pre-training with frozen image
  encoders and large language models, 2023{\natexlab{b}}.
\newblock URL \url{https://arxiv.org/abs/2301.12597}.

\bibitem[Li et~al.(2025{\natexlab{c}})Li, Zhao, Bisht, Uddin, Kim, Zhang, and
  Xu]{Li_2025_CVPR}
Xingjian Li, Qiming Zhao, Neelesh Bisht, Mostofa~Rafid Uddin, Jin~Yu Kim, Bryan
  Zhang, and Min Xu.
\newblock Diffcam: Data-driven saliency maps by capturing feature differences.
\newblock In \emph{Proceedings of the IEEE/CVF Conference on Computer Vision
  and Pattern Recognition (CVPR)}, pages 10327--10337, June 2025{\natexlab{c}}.

\bibitem[Liang and Zou(2022)]{liang2022metashiftdatasetdatasetsevaluating}
Weixin Liang and James Zou.
\newblock Metashift: A dataset of datasets for evaluating contextual
  distribution shifts and training conflicts, 2022.
\newblock URL \url{https://arxiv.org/abs/2202.06523}.

\bibitem[Lin and Zhang(2023)]{doi:10.1073/pnas.2303647120}
Kevin~Z. Lin and Nancy~R. Zhang.
\newblock Quantifying common and distinct information in single-cell multimodal
  data with tilted canonical correlation analysis.
\newblock \emph{Proceedings of the National Academy of Sciences}, 120\penalty0
  (32):\penalty0 e2303647120, 2023.
\newblock \doi{10.1073/pnas.2303647120}.
\newblock URL \url{https://www.pnas.org/doi/abs/10.1073/pnas.2303647120}.

\bibitem[Lindsey et~al.(1985)Lindsey, Webster, and
  Halpern]{Lindsey1985CanonicalCA}
Hal Lindsey, J.~T. Webster, and Sharon~K. Halpern.
\newblock Canonical correlation as a discriminant tool in a periodontal
  problem.
\newblock \emph{Biometrical Journal}, 27:\penalty0 257--264, 1985.
\newblock URL \url{https://api.semanticscholar.org/CorpusID:120008659}.

\bibitem[Lundberg and Lee(2017)]{lundberg2017unifiedapproachinterpretingmodel}
Scott Lundberg and Su-In Lee.
\newblock A unified approach to interpreting model predictions, 2017.
\newblock URL \url{https://arxiv.org/abs/1705.07874}.

\bibitem[Melzer et~al.(2001)Melzer, Reiter, and
  Bischof]{10.1007/3-540-44668-0_50}
Thomas Melzer, Michael Reiter, and Horst Bischof.
\newblock Nonlinear feature extraction using generalized canonical correlation
  analysis.
\newblock In Georg Dorffner, Horst Bischof, and Kurt Hornik, editors,
  \emph{Artificial Neural Networks --- ICANN 2001}, pages 353--360, Berlin,
  Heidelberg, 2001. Springer Berlin Heidelberg.
\newblock ISBN 978-3-540-44668-2.

\bibitem[Ming et~al.(2022)Ming, Cai, Gu, Sun, Li, and
  Li]{ming2022delvingoutofdistributiondetectionvisionlanguage}
Yifei Ming, Ziyang Cai, Jiuxiang Gu, Yiyou Sun, Wei Li, and Yixuan Li.
\newblock Delving into out-of-distribution detection with vision-language
  representations, 2022.
\newblock URL \url{https://arxiv.org/abs/2211.13445}.

\bibitem[Nie et~al.(2024)Nie, Zhang, Fang, Liu, Han, and
  Tian]{nie2024outofdistribution}
Jun Nie, Yonggang Zhang, Zhen Fang, Tongliang Liu, Bo~Han, and Xinmei Tian.
\newblock Out-of-distribution detection with negative prompts.
\newblock In \emph{The Twelfth International Conference on Learning
  Representations}, 2024.
\newblock URL \url{https://openreview.net/forum?id=nanyAujl6e}.

\bibitem[Park et~al.(2021)Park, Awadalla, Kohno, and
  Patel]{park2021reliabletrustworthymachinelearning}
Chunjong Park, Anas Awadalla, Tadayoshi Kohno, and Shwetak Patel.
\newblock Reliable and trustworthy machine learning for health using dataset
  shift detection, 2021.
\newblock URL \url{https://arxiv.org/abs/2110.14019}.

\bibitem[Park et~al.(2019{\natexlab{a}})Park, Darrell, and
  Rohrbach]{Park_2019_ICCV}
Dong~Huk Park, Trevor Darrell, and Anna Rohrbach.
\newblock Robust change captioning.
\newblock In \emph{Proceedings of the IEEE/CVF International Conference on
  Computer Vision (ICCV)}, October 2019{\natexlab{a}}.

\bibitem[Park et~al.(2019{\natexlab{b}})Park, Darrell, and
  Rohrbach]{park2019robustchangecaptioning}
Dong~Huk Park, Trevor Darrell, and Anna Rohrbach.
\newblock Robust change captioning, 2019{\natexlab{b}}.
\newblock URL \url{https://arxiv.org/abs/1901.02527}.

\bibitem[Park et~al.(2023)Park, Georgiev, Ilyas, Leclerc, and
  Madry]{park2023trakattributingmodelbehavior}
Sung~Min Park, Kristian Georgiev, Andrew Ilyas, Guillaume Leclerc, and
  Aleksander Madry.
\newblock Trak: Attributing model behavior at scale, 2023.
\newblock URL \url{https://arxiv.org/abs/2303.14186}.

\bibitem[Peng et~al.(2023)Peng, Wang, Dong, Hao, Huang, Ma, and
  Wei]{peng2023kosmos2groundingmultimodallarge}
Zhiliang Peng, Wenhui Wang, Li~Dong, Yaru Hao, Shaohan Huang, Shuming Ma, and
  Furu Wei.
\newblock Kosmos-2: Grounding multimodal large language models to the world,
  2023.
\newblock URL \url{https://arxiv.org/abs/2306.14824}.

\bibitem[Perone et~al.(2018)Perone, Ballester, Barros, and
  Cohen-Adad]{Perone2018UnsupervisedDA}
Christian~Samuel Perone, Pedro~Lemos Ballester, Rodrigo~C. Barros, and Julien
  Cohen-Adad.
\newblock Unsupervised domain adaptation for medical imaging segmentation with
  self-ensembling.
\newblock \emph{NeuroImage}, 194:\penalty0 1--11, 2018.
\newblock URL \url{https://api.semanticscholar.org/CorpusID:53432181}.

\bibitem[Radford et~al.(2021)Radford, Kim, Hallacy, Ramesh, Goh, Agarwal,
  Sastry, Askell, Mishkin, Clark, Krueger, and
  Sutskever]{radford2021learningtransferablevisualmodels}
Alec Radford, Jong~Wook Kim, Chris Hallacy, Aditya Ramesh, Gabriel Goh,
  Sandhini Agarwal, Girish Sastry, Amanda Askell, Pamela Mishkin, Jack Clark,
  Gretchen Krueger, and Ilya Sutskever.
\newblock Learning transferable visual models from natural language
  supervision, 2021.
\newblock URL \url{https://arxiv.org/abs/2103.00020}.

\bibitem[Ribeiro et~al.(2016)Ribeiro, Singh, and
  Guestrin]{ribeiro2016whyitrustyou}
Marco~Tulio Ribeiro, Sameer Singh, and Carlos Guestrin.
\newblock "why should i trust you?": Explaining the predictions of any
  classifier, 2016.
\newblock URL \url{https://arxiv.org/abs/1602.04938}.

\bibitem[Rousu et~al.(2013)Rousu, Agranoff, Sodeinde, Shawe-Taylor, and
  Fernandez-Reyes]{Rousu2013-gc}
Juho Rousu, Daniel~D Agranoff, Olugbemiro Sodeinde, John Shawe-Taylor, and
  Delmiro Fernandez-Reyes.
\newblock Biomarker discovery by sparse canonical correlation analysis of
  complex clinical phenotypes of tuberculosis and malaria.
\newblock \emph{PLoS Comput. Biol.}, 9\penalty0 (4):\penalty0 e1003018, April
  2013.

\bibitem[Sam et~al.(2025)Sam, Willmott, Semedo, and
  Kolter]{sam2025finetuningclipreasonpairwise}
Dylan Sam, Devin Willmott, Joao~D. Semedo, and J.~Zico Kolter.
\newblock Finetuning clip to reason about pairwise differences, 2025.
\newblock URL \url{https://arxiv.org/abs/2409.09721}.

\bibitem[Santurkar et~al.(2021)Santurkar, Tsipras, and
  Madry]{santurkar2021breeds}
Shibani Santurkar, Dimitris Tsipras, and Aleksander Madry.
\newblock {BREEDS}: Benchmarks for subpopulation shift.
\newblock In \emph{International Conference on Learning Representations}, 2021.
\newblock URL \url{https://openreview.net/forum?id=mQPBmvyAuk}.

\bibitem[Sarkar and Chakraborty(2015)]{Sarkar2015-yw}
B~K Sarkar and Chiranjib Chakraborty.
\newblock {DNA} pattern recognition using canonical correlation algorithm.
\newblock \emph{J. Biosci.}, 40\penalty0 (4):\penalty0 709--719, October 2015.

\bibitem[Schell and Gardner(1993)]{Schell1993ProgrammableCC}
Stephan~V. Schell and William~A. Gardner.
\newblock Programmable canonical correlation analysis: a flexible framework for
  blind adaptive spatial filtering.
\newblock \emph{Proceedings of 27th Asilomar Conference on Signals, Systems and
  Computers}, pages 647--652 vol.1, 1993.
\newblock URL \url{https://api.semanticscholar.org/CorpusID:29687139}.

\bibitem[Selvaraju et~al.(2019)Selvaraju, Cogswell, Das, Vedantam, Parikh, and
  Batra]{Selvaraju_2019}
Ramprasaath~R. Selvaraju, Michael Cogswell, Abhishek Das, Ramakrishna Vedantam,
  Devi Parikh, and Dhruv Batra.
\newblock Grad-cam: Visual explanations from deep networks via gradient-based
  localization.
\newblock \emph{International Journal of Computer Vision}, 128\penalty0
  (2):\penalty0 336–359, October 2019.
\newblock ISSN 1573-1405.
\newblock \doi{10.1007/s11263-019-01228-7}.
\newblock URL \url{http://dx.doi.org/10.1007/s11263-019-01228-7}.

\bibitem[Seoane et~al.(2014)Seoane, Campbell, Day, Casas, and
  Gaunt]{Seoane2014-js}
Jose~A Seoane, Colin Campbell, Ian N~M Day, Juan~P Casas, and Tom~R Gaunt.
\newblock Canonical correlation analysis for gene-based pleiotropy discovery.
\newblock \emph{PLoS Comput. Biol.}, 10\penalty0 (10):\penalty0 e1003876,
  October 2014.

\bibitem[Sha et~al.(2023)Sha, Bao, Liu, Yang, Wen, Wen, Cui, Tong, Moore,
  Saykin, Davatzikos, Long, Shen, and {Alzheimer's Disease Neuroimaging
  Initiative}]{Sha2023-ct}
Jiahang Sha, Jingxuan Bao, Kefei Liu, Shu Yang, Zixuan Wen, Junhao Wen, Yuhan
  Cui, Boning Tong, Jason~H Moore, Andrew~J Saykin, Christos Davatzikos,
  Qi~Long, Li~Shen, and {Alzheimer's Disease Neuroimaging Initiative}.
\newblock Preference matrix guided sparse canonical correlation analysis for
  mining brain imaging genetic associations in alzheimer's disease.
\newblock \emph{Methods}, 218:\penalty0 27--38, October 2023.

\bibitem[Shah et~al.(2022)Shah, Park, Ilyas, and
  Madry]{shah2022modeldiffframeworkcomparinglearning}
Harshay Shah, Sung~Min Park, Andrew Ilyas, and Aleksander Madry.
\newblock Modeldiff: A framework for comparing learning algorithms, 2022.
\newblock URL \url{https://arxiv.org/abs/2211.12491}.

\bibitem[Shen and Thompson(2020)]{Shen2020-iw}
Li~Shen and Paul~M Thompson.
\newblock Brain imaging genomics: Integrated analysis and machine learning.
\newblock \emph{Proc. IEEE Inst. Electr. Electron. Eng.}, 108\penalty0
  (1):\penalty0 125--162, January 2020.

\bibitem[Stocco and Tonella(2021)]{Stocco2021ConfidencedrivenWR}
Andrea Stocco and Paolo Tonella.
\newblock Confidence‐driven weighted retraining for predicting
  safety‐critical failures in autonomous driving systems.
\newblock \emph{Journal of Software (Malden, Ma)}, 34, 2021.
\newblock URL \url{https://api.semanticscholar.org/CorpusID:241784606}.

\bibitem[Wang et~al.(2022{\natexlab{a}})Wang, Yang, Hu, Li, Lin, Gan, Liu, Liu,
  and Wang]{wang2022gitgenerativeimagetotexttransformer}
Jianfeng Wang, Zhengyuan Yang, Xiaowei Hu, Linjie Li, Kevin Lin, Zhe Gan,
  Zicheng Liu, Ce~Liu, and Lijuan Wang.
\newblock Git: A generative image-to-text transformer for vision and language,
  2022{\natexlab{a}}.
\newblock URL \url{https://arxiv.org/abs/2205.14100}.

\bibitem[Wang et~al.(2022{\natexlab{b}})Wang, Lan, Liu, Ouyang, Qin, Lu, Chen,
  Zeng, and Yu]{wang2022generalizingunseendomainssurvey}
Jindong Wang, Cuiling Lan, Chang Liu, Yidong Ouyang, Tao Qin, Wang Lu, Yiqiang
  Chen, Wenjun Zeng, and Philip~S. Yu.
\newblock Generalizing to unseen domains: A survey on domain generalization,
  2022{\natexlab{b}}.
\newblock URL \url{https://arxiv.org/abs/2103.03097}.

\bibitem[Wang et~al.(2023)Wang, Montoya, Munechika, Yang, Hoover, and
  Chau]{wang2022diffusiondb}
Zijie~J. Wang, Evan Montoya, David Munechika, Haoyang Yang, Benjamin Hoover,
  and Duen~Horng Chau.
\newblock {D}iffusion{DB}: A large-scale prompt gallery dataset for
  text-to-image generative models.
\newblock In \emph{Proceedings of the 61st Annual Meeting of the Association
  for Computational Linguistics (Volume 1: Long Papers)}, pages 893--911,
  Toronto, Canada, July 2023. Association for Computational Linguistics.
\newblock \doi{10.18653/v1/2023.acl-long.51}.
\newblock URL \url{https://aclanthology.org/2023.acl-long.51/}.

\bibitem[Wong et~al.(1980)Wong, Fung, and Lau]{PhysRevA.22.1272}
K.~W. Wong, P.~C.~W. Fung, and C.~C. Lau.
\newblock Study of the mathematical approximations made in the
  basis-correlation method and those made in the canonical-transformation
  method for an interacting bose gas.
\newblock \emph{Phys. Rev. A}, 22:\penalty0 1272--1286, Sep 1980.
\newblock \doi{10.1103/PhysRevA.22.1272}.
\newblock URL \url{https://link.aps.org/doi/10.1103/PhysRevA.22.1272}.

\bibitem[Yao et~al.(2022)Yao, Wang, and
  Jin]{yao2022imagedifferencecaptioningpretraining}
Linli Yao, Weiying Wang, and Qin Jin.
\newblock Image difference captioning with pre-training and contrastive
  learning, 2022.
\newblock URL \url{https://arxiv.org/abs/2202.04298}.

\bibitem[Ye et~al.(2025)Ye, Jiang, Xie, Zheng, Ma, Cao, Guo, Qi, He, Tian,
  Coffee, Zeng, Li, Ting-hao, Huang, Wang, Rehg, Kautz, and
  Zhang]{ye2025cleverhansmiragecomprehensive}
Wenqian Ye, Luyang Jiang, Eric Xie, Guangtao Zheng, Yunsheng Ma, Xu~Cao,
  Dongliang Guo, Daiqing Qi, Zeyu He, Yijun Tian, Megan Coffee, Zhe Zeng, Sheng
  Li, Ting-hao, Huang, Ziran Wang, James~M. Rehg, Henry Kautz, and Aidong
  Zhang.
\newblock The clever hans mirage: A comprehensive survey on spurious
  correlations in machine learning, 2025.
\newblock URL \url{https://arxiv.org/abs/2402.12715}.

\bibitem[You et~al.(2023)You, Gu, Ham, Park, Kim, Hong, Baek, and
  Roh]{You_2023}
Kihyun You, Jawook Gu, Jiyeon Ham, Beomhee Park, Jiho Kim, Eun~K. Hong,
  Woonhyuk Baek, and Byungseok Roh.
\newblock \emph{CXR-CLIP: Toward Large Scale Chest X-ray Language-Image
  Pre-training}, page 101–111.
\newblock Springer Nature Switzerland, 2023.
\newblock ISBN 9783031438950.
\newblock \doi{10.1007/978-3-031-43895-0_10}.
\newblock URL \url{http://dx.doi.org/10.1007/978-3-031-43895-0_10}.

\bibitem[Yu et~al.(2022)Yu, Xu, Koh, Luong, Baid, Wang, Vasudevan, Ku, Yang,
  Ayan, Hutchinson, Han, Parekh, Li, Zhang, Baldridge, and Wu]{yu2022parti}
Jiahui Yu, Yuanzhong Xu, Jing~Yu Koh, Thang Luong, Gunjan Baid, Zirui Wang,
  Vijay Vasudevan, Alexander Ku, Yinfei Yang, Burcu~Karagol Ayan, Ben
  Hutchinson, Wei Han, Zarana Parekh, Xin Li, Han Zhang, Jason Baldridge, and
  Yonghui Wu.
\newblock Scaling autoregressive models for content-rich text-to-image
  generation.
\newblock \emph{Transactions on Machine Learning Research}, 2022.
\newblock ISSN 2835-8856.
\newblock URL \url{https://openreview.net/forum?id=AFDcYJKhND}.
\newblock Featured Certification.

\bibitem[Zhang et~al.(2021)Zhang, Wu, Yan, Wipf, and
  Yu]{zhang2021canonicalcorrelationanalysisselfsupervised}
Hengrui Zhang, Qitian Wu, Junchi Yan, David Wipf, and Philip~S. Yu.
\newblock From canonical correlation analysis to self-supervised graph neural
  networks, 2021.
\newblock URL \url{https://arxiv.org/abs/2106.12484}.

\bibitem[Zhao et~al.(2025)Zhao, Liu, Wen, Tan, and Qi]{Zhao_2025_ICCV}
Shizhen Zhao, Jiahui Liu, Xin Wen, Haoru Tan, and Xiaojuan Qi.
\newblock Equipping vision foundation model with mixture of experts for
  out-of-distribution detection.
\newblock In \emph{Proceedings of the IEEE/CVF International Conference on
  Computer Vision (ICCV)}, pages 1751--1761, October 2025.

\bibitem[Zheng et~al.(2023)Zheng, Chiang, Sheng, Zhuang, Wu, Zhuang, Lin, Li,
  Li, Xing, Zhang, Gonzalez, and
  Stoica]{zheng2023judgingllmasajudgemtbenchchatbot}
Lianmin Zheng, Wei-Lin Chiang, Ying Sheng, Siyuan Zhuang, Zhanghao Wu, Yonghao
  Zhuang, Zi~Lin, Zhuohan Li, Dacheng Li, Eric~P. Xing, Hao Zhang, Joseph~E.
  Gonzalez, and Ion Stoica.
\newblock Judging llm-as-a-judge with mt-bench and chatbot arena, 2023.
\newblock URL \url{https://arxiv.org/abs/2306.05685}.

\bibitem[Zhong et~al.(2023)Zhong, Zhang, Li, Ahn, Klein, and
  Steinhardt]{zhong2023goaldrivendiscoverydistributional}
Ruiqi Zhong, Peter Zhang, Steve Li, Jinwoo Ahn, Dan Klein, and Jacob
  Steinhardt.
\newblock Goal driven discovery of distributional differences via language
  descriptions, 2023.
\newblock URL \url{https://arxiv.org/abs/2302.14233}.

\bibitem[Zhou et~al.(2015)Zhou, Khosla, Lapedriza, Oliva, and
  Torralba]{zhou2015learningdeepfeaturesdiscriminative}
Bolei Zhou, Aditya Khosla, Agata Lapedriza, Aude Oliva, and Antonio Torralba.
\newblock Learning deep features for discriminative localization, 2015.
\newblock URL \url{https://arxiv.org/abs/1512.04150}.

\bibitem[Zhou et~al.(2023)Zhou, Tarzanagh, Hou, Tong, Xu, Feng, Long, and
  Shen]{zhou2023faircanonicalcorrelationanalysis}
Zhuoping Zhou, Davoud~Ataee Tarzanagh, Bojian Hou, Boning Tong, Jia Xu, Yanbo
  Feng, Qi~Long, and Li~Shen.
\newblock Fair canonical correlation analysis, 2023.
\newblock URL \url{https://arxiv.org/abs/2309.15809}.

\bibitem[Zhu et~al.(2022)Zhu, Liang, and Zou]{zhu2022gsclipframeworkexplaining}
Zhiying Zhu, Weixin Liang, and James Zou.
\newblock Gsclip : A framework for explaining distribution shifts in natural
  language, 2022.
\newblock URL \url{https://arxiv.org/abs/2206.15007}.

\end{thebibliography}
\bibliographystyle{plainnat}

\newpage
\appendix
\onecolumn

\section{Additional Related Work}
\label{app:RelatedWork}

\subsection{Canonical Correlation Analysis}
\label{app:cca}
Canonical Correlation Analysis (CCA) is a classical multivariate statistical technique ~\citep{10.1093/biomet/28.3-4.321} that identifies pairs of linear projections of two multivariate variable sets such that the projected variables are maximally correlated. For two random variable $X \in \mathbb{R}^m$ and $Y \in \mathbb{R}^m$, their covariance matrix is $\Sigma_{XY} = Cov(X,Y)$. CCA aims at seeking two vectors $a \in \mathbb{R}^m$ and $b \in \mathbb{R}^n$ such that the correlation \[\rho = corr(a^\top X, b^\top Y) = \frac{a^\top \Sigma_{XY} b}{\sqrt{a^\top \Sigma_{XX}a}\sqrt{b^\top \Sigma_{YY}b}}\] is maximized. Formally the objective is:
\[ 
\max_{a,b} a^\top \Sigma_{XY} b, s.t. a^\top \Sigma_{XX}a = b^\top \Sigma_{YY}b = 1.
\]
For multi-dimensional projections, CCA finds a sequence of orthogonal projection pairs that are maximally correlated and uncorrelated with previous pairs~\citep{10.1007/978-1-4612-4228-4_3, zhang2021canonicalcorrelationanalysisselfsupervised}. Kernel canonical correlation analysis (Kernel CCA) introduced by ~\citep{akaho2007kernelmethodcanonicalcorrelation, 10.1007/3-540-44668-0_50, Bach2003KernelIC} extends CCA to nonlinear-relationships by mapping the data into reproducing kernel Hilbert spaces. Given two random variable $X$ and $Y$, kernel CCA aims to find maximally correlated nonlinear projections, restricted to reproducing kernel Hilbert spaces with corresponding kernels. Both CCA and KCCA are techniques for learning representation that are maximally predictive across two views of the data~\citep{10.5555/1248659.1248673, pmlr-v28-andrew13}. 

CCA and its variants have been widely applied across diverse scientific domains, including medicine~\citep{doi:10.1073/pnas.2303647120, Lindsey1985CanonicalCA}, physics~\citep{PhysRevA.22.1272}, time-series modeling~\citep{b1ef434def3447f68b390e1f70458f53}, and signal processing~\citep{Schell1993ProgrammableCC}, among others~\citep{zhou2023faircanonicalcorrelationanalysis}. Beyond these areas, CCA has also seen extensive use in neuroscience, machine learning, and bioinformatics~\citep{Shen2020-iw, Sha2023-ct}, with numerous applications in computational biology~\citep{Seoane2014-js, Rousu2013-gc, Sarkar2015-yw}. This breadth of applications highlights the versatility of CCA as a general-purpose tool for extracting relationships between multivariate variables, making it a foundational technique in scientific research~\citep{zhou2023faircanonicalcorrelationanalysis}.

\begin{algorithm}[!t]
\small
\caption{CCDiff: Discover Visual Differences via Inverse CCA}
\label{alg:ccdiff}
\begin{algorithmic}[1]
\Require Image Sets $\mathcal{D}_A$, $\mathcal{D}_B$; Concept Bank $\mathcal{K}$;
\Ensure Ranked distinctive concepts $\mathcal{L}_A$, $\mathcal{L}_B$

\State \textbf{Embed Images and Concept Bank}
\State $\mathbf{X}_A, \mathbf{X}_B \gets \text{CLIP}_{\text{image}}(\mathcal{D}_A), \text{CLIP}_{\text{image}}(\mathcal{D}_B)$
\State $\mathbf{Y}_{\mathcal{K}} \gets \text{CLIP}_{\text{text}}(\mathcal{K})$

\State \textbf{Concept Selection via Average Similarity}
\For{$s \in \{A, B\}$} \Comment{Process each image set $\mathcal{D}_s$}
    \State $\mathbf{S} \gets \tilde{\mathbf{X}}_s \tilde{\mathbf{Y}}_{\mathcal{K}}^\top$ \Comment{Cosine similarity matrix}
    \State $\mathbf{a}_s \gets \text{mean}(\mathbf{S}, \text{axis}=0)$ \Comment{Avg. similarity per concept}
    \State Select top-$k$ indices by $\mathbf{a}_s \to I_s$
    \State $\mathcal{K}_s \gets \{\mathcal{K}[i] : i \in I_s\}$
    \State $\mathbf{Y}_s \gets \mathbf{Y}_{\mathcal{K}}[I_s]$
    \State $\mathbf{s}_s \gets \mathbf{a}_s[I_s]$ \Comment{Relevance scores}
\EndFor

\State \textbf{Standardize Image and Concept Embeddings}
\State $\mathbf{X}_s^{\text{std}} \gets \text{Standardize}(\mathbf{X}_s),\; \forall s \in \{A,B\}$
\State $\mathbf{Y}_s^{\text{std}} \gets \text{Standardize}(\mathbf{Y}_s),\; \forall s \in \{A,B\}$

\State \textbf{Inverse CCA Analysis}
\For{each ordered pair $(c, i) \in \{(A,B), (B,A)\}$}
    \State Pair images from $\mathbf{X}_i^{\text{std}}$ with $\mathbf{Y}_c^{\text{std}}$ (modulo pairing)
    \State Fit CCA and rank components by ascending $|\rho_i|$
    \For{each low-correlation component}
        \State Map text direction to closest concept $t$ in $\mathcal{K}_c$
        \State Store candidate: $(t, \rho, s_{c,t})$ \Comment{$s_{c,t}$ is relevance score for concept $t$ in set $c$}
    \EndFor
\EndFor

\State \textbf{Score and Rank Concepts}
\For{each candidate tuple $(t, \rho, s_{c,t})$ with set $c$}
    \State $S_{\text{corr}}(t) \gets 1- |\rho|$
    \State $S_{\text{sim}}(t) \gets (s_{c,t} - s_c^{\min}) / (s_c^{\max} - s_c^{\min})$
    \State $S_{\text{ccdiff}}(t) \gets \alpha \cdot S_{\text{sim}}(t) + (1- \alpha) \cdot S_{\text{corr}}(t)$
\EndFor

\State Sort candidates by $S_{\text{ccdiff}}(t)$ descending $\to \mathcal{L}_A, \mathcal{L}_B$

\State \textbf{return} $\mathcal{L}_A, \mathcal{L}_B$
\end{algorithmic}
\end{algorithm}

\subsection{Out-of-distribution Detection}
A core challenge in reliable machine learning is the detection of distribution shifts, as models often fail silently on out-of-distribution (OOD) data, raising critical safety concerns in deployment~\citep{hendrycks2018baselinedetectingmisclassifiedoutofdistribution}. Recent work on OOD detection for foundation models has pursued diverse strategies, particularly leveraging vision–language models such as CLIP. One line of work augments the CLIP model with a text generation module to produce candidate unseen labels, computing an OOD score based on the relative softmax mass assigned to generated versus known class label embeddings~\citep{Esmaeilpour_2022}. Another approach learns class-specific negative CLIP prompts, classifying inputs as OOD when their image embeddings exhibit higher similarity to negative prompts than to positive class prompts ~\citep{nie2024outofdistribution}. Another complementary zero-shot approach leverages the inherent alignment between vision and language features in CLIP to compute OOD Score via Maximum Concept Matching (MCM)~\citep{ming2022delvingoutofdistributiondetectionvisionlanguage}.  In parallel some of the previous work focuses on deriving OOD detection scores directly from model confidence outputs, such as maximum softmax probability~\citep{hendrycks2018baselinedetectingmisclassifiedoutofdistribution}, synthesizing near-boundary OOD samples to explicitly refine the in- and out-of-distribution decision boundary~\citep{Li_2025_ICCV}, or adapting foundation models to better separate in- and out-of-distribution data~\citep{Zhao_2025_ICCV}. While effective at detecting the presence of a distribution shift, these approaches are fundamentally limited in explaining the nature of the shift in a way that is actionable or understandable to users. Our work differs with this line of research by describing the shifts or differences with natural languages. 
\subsection{Foundation Models for Difference Captioning}
A parallel line of work focuses on solving the difference captioning task through training specialized foundation models on paired image data, following a supervised or contrastive learning paradigm. For example, \citep{yao2022imagedifferencecaptioningpretraining} proposes a self-supervised pre-training framework that leverages tasks such as masked language modeling and fine-grained difference alignment, supported by cross-task data augmentation. However, these approaches remain constrained by a heavy dependence on domain-specific pre-training and multi-stage optimization, resulting in significant computational overhead and limited adaptability to new domains and resource-constrained settings. Similarly, OneDiff~\citep{hu2025onediffgeneralistmodelimage} proposes a generalist model. While achieving strong performance, it relies on a two-stage training pipeline that requires large-scale supervised data and substantial GPU resource, making it impractical for lightweight settings. Another related approach ~\citep{sam2025finetuningclipreasonpairwise} proposes fine-tuning CLIP to understand differences between images, but this method also required additional training with synthetic data, adding further computational cost.

Notably, all of these approaches focus on modeling differences between individual image pairs through training-intensive pipelines, whereas CCDiff instead targets set-level difference discovery directly from frozen multimodal embeddings without additional model training.


\subsection{Explainable AI}
The work of set difference captioning is also relevant to the field of explanaible AI ~\citep{VisDiff}. The evolution of explainable AI has recently expanded from local feature attribution, which explains individual predictions by highlighting influential input features (e,g, LIME~\citep{ribeiro2016whyitrustyou}, CAM~\citep{zhou2015learningdeepfeaturesdiscriminative}, Grad-CAM ~\citep{Selvaraju_2019}, Diff-CAM ~\citep{Li_2025_CVPR}, SHAP ~\citep{lundberg2017unifiedapproachinterpretingmodel}, MILAN ~\citep{hernandez2022naturallanguagedescriptionsdeep} etc.) towards data-centric and dataset-level explanations. This emerging direction seeks to understand the model behaviour through the structure and composition of the data itself, for e.g. by identifying influential training samples that that exert a significant influence on model outputs~\citep{park2023trakattributingmodelbehavior, shah2022modeldiffframeworkcomparinglearning}, or discovering interpretable data subgroups and distributional difference~\citep{chung2019automateddataslicingmodel, deon2021spotlightgeneralmethoddiscovering,  Eyuboglu2022DominoDS, VisDiff}. 
Our set difference captioning formulation aligns naturally with these dataset-level explainability objectives. In this context, CCDiff introduces a purely data-driven, model-agnostic approach to explainability: instead of interpreting why a model makes a certain decision, it directly characterizes the distributional difference between two image sets in natural language, providing a data‑centric explanation for differential model performance. By moving from pixel-level saliency to set-level semantic descriptions, CCDiff enables high level debugging and insight into dataset shifts, effectively bridging dataset understanding and explainable-AI without relying on model internal or instance-specific attributions.

\subsection{Relation to Multimodal Retrieval}
\label{app:retrieval}
More broadly, unlike traditional multimodal retrieval, which ranks candidates against a single image query, set difference captioning requires identifying descriptions that reflect distributional differences across entire image sets. While CCDiff ranks textual candidates from a pool, similar in form to retrieval, its objective is fundamentally different: it seeks concepts that are discriminative at the set level, rather than semantically aligned to any individual image.

\section{Additional Details on VisDiffBench Evaluation}
\label{app:visdiffbench}

\subsection{Dataset Details}
\label{app:visdiffbench_dataset}
Each set contains 100 images, retrieved using paired sentences as search queries. While VisDiffBench also includes a small number of paired sets from ImageNet-R and ImageNet*, which contain AI-generated or edited images, we restrict our quantitative evaluation to the PairedImageSets subset to ensure reliable benchmarking, as these pairs are reliable human-annotated collections of real images.

\subsection{Deduplication}
\label{app:deduplication}
Since multiple text-space directions from low-correlation CCA components can map to the same textual concept, we remove duplicate candidates in the final ranked lists after scoring. For each unique text description, we retain only the instance with the highest $S_{\text{ccdiff}}(t)$ score, ensuring that each distinctive concept appears at most once in the final output.

\subsection{Statistical Analysis and Evaluator Reliability}
\label{app:statistical_analysis}

\paragraph{Confidence Intervals} To quantify uncertainty in the reported accuracies, we compute 95\% confidence intervals for CCDiff using bootstrap resampling over the 50 image-set pairs in each VisDiffBench split. As shown in Table~\ref{tab:visdiffbench_confidence_intervals}, the intervals remain concentrated around the reported Acc@1 and Acc@5 values, indicating that the estimates are stable under resampling. On Hard, the marginal CCDiff Acc@1 interval of $[0.62, 0.78]$ lies above the VisDiff point estimate of 0.61, although the paired comparison below is not statistically significant.

\begin{table}[t]
\caption{95\% bootstrap confidence intervals for CCDiff over the 50 image-set pairs in each VisDiffBench split.}
\label{tab:visdiffbench_confidence_intervals}
\centering
\setlength{\tabcolsep}{6pt}
\begin{small}
\begin{tabular}{lcccc}
\toprule
Split & Acc@1 & 95\% CI & Acc@5 & 95\% CI \\
\midrule
Easy & 0.96 & $[0.92, 0.99]$ & 0.99 & $[0.97, 1.00]$ \\
Medium & 0.76 & $[0.68, 0.84]$ & 0.86 & $[0.80, 0.92]$ \\
Hard & 0.70 & $[0.62, 0.78]$ & 0.79 & $[0.70, 0.87]$ \\
\bottomrule
\end{tabular}
\end{small}
\vspace{-3mm}
\end{table}

\paragraph{Paired Significance Tests} Since CCDiff and VisDiff are evaluated on the same image-set pairs, we apply a paired bootstrap to their per-pair differences. Table~\ref{tab:visdiffbench_paired_significance} compares CCDiff with the VisDiff configuration using the \textit{Caption (BLIP-2 + GPT-4)} proposer and \textit{Feature (CLIP)} ranker. For Acc@1, CCDiff significantly outperforms VisDiff Overall ($\Delta = +0.06$, $p = 0.024$), and the gain is also significant on Easy ($\Delta = +0.08$, $p = 0.005$). The Medium and Hard Acc@1 differences are positive but not statistically significant, with $p = 0.894$ and $p = 0.152$, respectively, reflecting the limited sample size of 50 pairs per split. In particular, the paired Hard interval of $[-0.03, +0.21]$ contains zero. Acc@5 remains at parity across the splits because both methods almost always recover the correct difference within the top-5, leaving little headroom on this metric.

\begin{table}[t]
\caption{Paired-bootstrap comparison of CCDiff and the VisDiff caption-based configuration on VisDiffBench. $\Delta$ denotes CCDiff minus VisDiff.}
\label{tab:visdiffbench_paired_significance}
\centering
\setlength{\tabcolsep}{4pt}
\begin{small}
\makebox[\columnwidth][c]{%
\begin{tabular}{llccccc}
\toprule
Metric & Split & CCDiff & VisDiff & $\Delta$ & 95\% CI & $p$ \\
\midrule
Acc@1 & Easy & 0.96 & 0.88 & $+0.08$ & $[+0.03, +0.14]$ & 0.005 \\
Acc@1 & Medium & 0.76 & 0.75 & $+0.01$ & $[-0.07, +0.10]$ & 0.894 \\
Acc@1 & Hard & 0.70 & 0.61 & $+0.09$ & $[-0.03, +0.21]$ & 0.152 \\
Acc@1 & Overall & 0.81 & 0.75 & $+0.06$ & $[+0.01, +0.11]$ & 0.024 \\
\midrule
Acc@5 & Easy & 0.99 & 0.99 & $+0.00$ & $[-0.03, +0.03]$ & 1.000 \\
Acc@5 & Medium & 0.86 & 0.86 & $+0.00$ & $[-0.08, +0.08]$ & 1.000 \\
Acc@5 & Hard & 0.79 & 0.80 & $-0.01$ & $[-0.09, +0.09]$ & 1.000 \\
Acc@5 & Overall & 0.88 & 0.88 & $+0.00$ & $[-0.04, +0.04]$ & 1.000 \\
\bottomrule
\end{tabular}}
\end{small}
\vspace{-3mm}
\end{table}

The per-split estimates should be interpreted in light of the 50-pair sample size. We additionally evaluate at larger scale on MetaShift with 1,379 pairs and on BREEDS with 50 pairs, where CCDiff remains competitive with VisDiff across the reported metrics.

\paragraph{Evaluator Reliability} We follow the exact GPT-4-based evaluation protocol used by VisDiff~\citep{VisDiff}. The evaluator assigns a raw score of 0, 1, or 2, corresponding to no match, a partial match, or a perfect match, which is normalized to 0, 0.5, or 1 for reporting. This protocol has been validated against human annotators with a Pearson correlation of $r = 0.80$~\citep{VisDiff}, consistent with prior findings that LLM-based evaluators can approximate human judgment~\citep{dubois2024alpacafarmsimulationframeworkmethods, zheng2023judgingllmasajudgemtbenchchatbot}. We use the same protocol for CCDiff and VisDiff, supporting direct comparability and reproducibility, and rely on this existing human validation rather than conducting a new human study.

\subsection{Stage-Level Computational Breakdown}
\label{app:stage_level_efficiency}

Table~\ref{tab:stage_level_efficiency} separates the shared candidate-generation and external evaluation stages from the core difference-discovery and ranking pipeline. Both methods use BLIP-2 for candidate generation and the same external GPT-4 judge for benchmark evaluation. In the core pipeline, VisDiff makes 3 GPT-4 proposer calls and uses approximately 3,369 tokens before a separate CLIP ranking pass. CCDiff makes 0 LLM calls and uses 0 LLM tokens because inverse-CCA replaces the GPT-4 proposer and CLIP reranker in a single pass. Consequently, CCDiff incurs no GPT-4 API cost during core difference discovery and ranking. Thus, all of VisDiff's LLM cost lies in the difference-discovery and ranking pipeline, while candidate generation is shared. The external GPT-4 evaluation is identical for both methods and is excluded from the call and token comparison. Including the shared stages and external evaluation, total runtime is 108.2 seconds for VisDiff and 48.6 seconds for CCDiff. Peak and total GPU memory are comparable at 13.0/22.0 GB for VisDiff and 13.5/22.5 GB for CCDiff, respectively, as reported in Table~\ref{tab:efficiency}.

\begin{table}[t]
\caption{Stage-level computational breakdown for VisDiff and CCDiff on VisDiffBench. LLM calls and tokens are counted through ranking. The shared external GPT-4 judge is excluded from call and token accounting and shown with dashes.}
\label{tab:stage_level_efficiency}
\centering
\setlength{\tabcolsep}{4pt}
\begin{small}
\resizebox{\columnwidth}{!}{%
\begin{tabular}{lllccc}
\toprule
Stage & Method & Component & LLM Calls & LLM Tokens & Runtime (s) \\
\midrule
Load + setup & Both & Config + data & -- & -- & 1.2 \\
Candidate generation & Both & BLIP-2 & 0 & 0 & 31.3 \\
\midrule
Difference discovery & VisDiff & GPT-4 proposer & 3 & $\sim$3{,}369 & 41.9 \\
& CCDiff & inverse-CCA & 0 & 0 & 13.4 \\
Ranking & VisDiff & CLIP & 0 & 0 & 31.1 \\
& CCDiff & inverse-CCA (same pass) & 0 & 0 & 0.0 \\
\midrule
Evaluation (GPT-4 judge) & Both & GPT-4 & -- & -- & 2.7 \\
\midrule
Total & VisDiff & -- & 3 & $\sim$3{,}369 & 108.2 \\
& CCDiff & -- & 0 & 0 & 48.6 \\
\bottomrule
\end{tabular}}
\end{small}
\vspace{-3mm}
\end{table}

\subsection{Additional Qualitative Results on VisDiffBench}
\label{app:additional_qualitative}
\begin{figure*}[t]
\centering
\includegraphics[width=\linewidth]{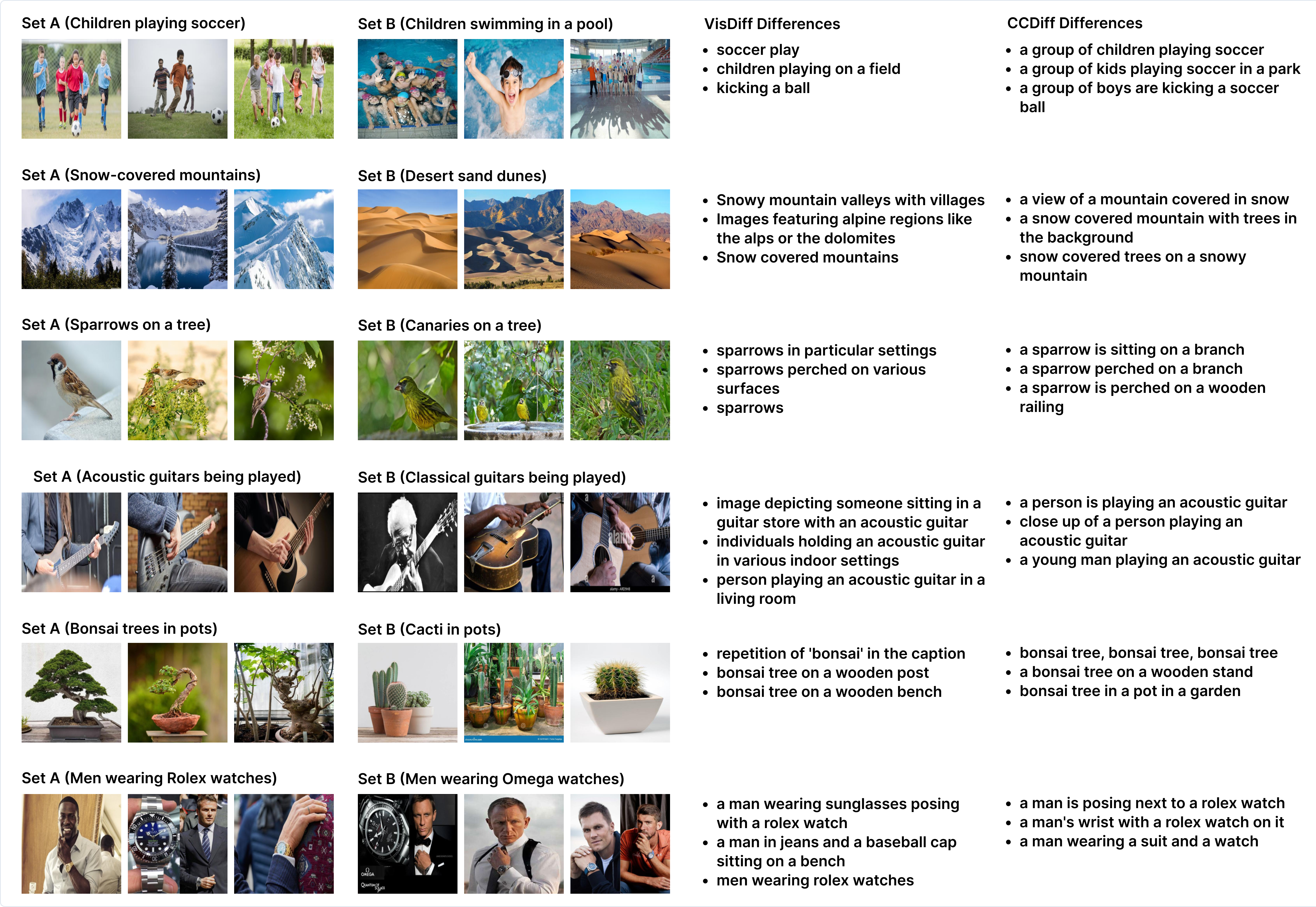}
\caption{Additional qualitative examples from VisDiffBench across difficulty levels (Easy, Medium, Hard), comparing differences discovered by VisDiff and CCDiff for representative image-set pairs.}
\label{fig:additional_qualitative}
\end{figure*}

Figure~\ref{fig:additional_qualitative} presents additional qualitative examples from VisDiffBench across Easy, Medium, and Hard difficulty levels, comparing differences discovered by VisDiff and CCDiff.

\section{Comparison with Naive VLM Baselines}
\label{app:naive_vlm_baselines}
To evaluate whether directly prompting vision-language models can serve as an alternative, we prompt LLaVA-1.5 and GPT-4o to generate the top-5 differences between two image sets in a single pass, without any intermediate proposal or ranking stage. The generated outputs are evaluated using the same GPT-4-based evaluator as CCDiff and VisDiff.

As shown in Table~\ref{tab:naive_vlm}, while GPT-4o improves over LLaVA-1.5, both approaches remain consistently below structured pipelines such as VisDiff and CCDiff (Table~\ref{tab:visdiffbench}), particularly on harder splits. This highlights that directly prompting VLMs does not reliably capture the most discriminative set-level distinctions, as they lack explicit mechanisms to contrast distributions across image sets.

\begin{table}[t]
\caption{Comparison with naive VLM baselines on VisDiffBench. Models are 
prompted to directly generate the top-5 differences without any proposal 
or ranking stage, and evaluated using the same GPT-4-based evaluator as 
CCDiff and VisDiff.}
\label{tab:naive_vlm}
\centering
\setlength{\tabcolsep}{3pt}
\begin{small}
\makebox[\columnwidth][c]{%
\begin{tabular}{lcccccc}
\toprule
Model &
\multicolumn{2}{c}{Easy} &
\multicolumn{2}{c}{Medium} &
\multicolumn{2}{c}{Hard} \\
\cmidrule(lr){2-3} \cmidrule(lr){4-5} \cmidrule(lr){6-7}
& Acc@1 & Acc@5 & Acc@1 & Acc@5 & Acc@1 & Acc@5 \\
\midrule
LLaVA-1.5 & 0.44 & 0.60 & 0.24 & 0.44 & 0.31 & 0.49 \\
GPT-4o    & 0.83 & 0.98 & 0.64 & 0.86 & 0.46 & 0.71 \\
\bottomrule
\end{tabular}}
\end{small}
\vspace{-3mm}
\end{table}

\section{Sensitivity to Candidate Concept Quality}
\label{app:captioner_sensitivity}
Since CCDiff operates on a pool of candidate textual concepts $\mathcal{K}$ that is agnostic to how these concepts are obtained, a natural question is how the choice of captioning model affects difference discovery performance. 

To study this effect, we evaluate CCDiff using candidate concepts generated by captioning models of varying capacity. As shown in Table~\ref{tab:captioner_comparison}, BLIP-2 achieves the strongest performance across all difficulty levels, with a clear margin across all splits. However, despite the large disparity in model size between BLIP-2 and lighter captioning models such as Kosmos~\citep{peng2023kosmos2groundingmultimodallarge} and GIT~\citep{wang2022gitgenerativeimagetotexttransformer}, they still achieve reasonable performance. This result suggests that difference discovery is relatively robust to the choice of captioning model, and does not strictly require large or proprietary language models. Even smaller captioning models are able to surface sufficiently informative candidate concepts for CCDiff to identify meaningful dataset-level differences. The improved performance of BLIP-2 can be attributed to higher-quality and more descriptive captions, likely stemming from its greater model capacity, but good results can still be achieved with significantly more lightweight alternatives.

\begin{table}[t]
\caption{Performance of CCDiff using different image captioning models for candidate concept generation on VisDiffBench. All methods use CLIP embeddings and the same inverse-CCA ranking pipeline.}
\label{tab:captioner_comparison}
\centering
\setlength{\tabcolsep}{3pt} 
\begin{small}
\makebox[\columnwidth][c]{%
\begin{tabular}{lcccccc}
\toprule
Captioner &
\multicolumn{2}{c}{Easy} &
\multicolumn{2}{c}{Medium} &
\multicolumn{2}{c}{Hard} \\
\cmidrule(lr){2-3} \cmidrule(lr){4-5} \cmidrule(lr){6-7}
& Acc@1 & Acc@5 & Acc@1 & Acc@5 & Acc@1 & Acc@5 \\
\midrule
BLIP-2  & \textbf{0.96} & \textbf{0.99} & \textbf{0.76} & \textbf{0.86} & \textbf{0.70} & \textbf{0.79} \\
Kosmos  & 0.90 & 0.95 & 0.59 & 0.71 & 0.52 & 0.67 \\
GIT     & 0.87 & 0.96 & 0.68 & 0.75 & 0.48 & 0.62 \\
\bottomrule
\end{tabular}}
\end{small}
\vspace{-3mm}
\end{table}

\subsection{Candidate Pool Analysis}
\label{app:candidate_pool_analysis}

\paragraph{Coverage and Oracle Performance} The candidate pool matters for any set difference captioning framework, including VisDiff, because every method degrades when the pool does not contain the distinguishing concept. To measure this dependence, for each pair we run the GPT-4 judge over all candidates and retain the best score. Candidate-pool recall records whether any candidate is correct, while oracle Acc@1 is the best possible score under perfect ranking. As shown in Table~\ref{tab:candidate_pool_coverage}, recall is 1.00 on every VisDiffBench split, indicating that the BLIP-2 pool almost always contains the relevant concept. Oracle Acc@1 reaches 1.00, 0.88, and 0.82 on Easy, Medium, and Hard, respectively, while CCDiff reaches 0.96, 0.76, and 0.70. CCDiff therefore performs close to the oracle ceiling, indicating that the remaining gap is primarily a ranking problem. Moreover, the matched ranking and latent-method ablations use the same BLIP-2 candidate pool and CLIP embeddings, so their controlled gains isolate the inverse-CCA mechanism rather than the pool.

\begin{table}[t]
\caption{Candidate-pool recall and oracle Acc@1 on VisDiffBench. Recall records whether the pool contains a correct candidate, while oracle Acc@1 is the best possible score under perfect ranking.}
\label{tab:candidate_pool_coverage}
\centering
\setlength{\tabcolsep}{6pt}
\begin{small}
\begin{tabular}{lccc}
\toprule
Split & Recall & Oracle Acc@1 & CCDiff Acc@1 \\
\midrule
Easy & 1.00 & 1.00 & 0.96 \\
Medium & 1.00 & 0.88 & 0.76 \\
Hard & 1.00 & 0.82 & 0.70 \\
\bottomrule
\end{tabular}
\end{small}
\vspace{-3mm}
\end{table}

\paragraph{Task-Specific Candidate Sources} The practicality of manually curated or no-caption vocabularies depends on the data domain because any candidate source must cover the concepts needed to express the possible differences. For some tasks, an online vocabulary or knowledge bank can provide this coverage. In medical imaging, established radiology lexicons already enumerate many findings of interest and can be used directly as a candidate pool, although our reported MIMIC-CXR experiment uses captions from a domain-adapted BLIP model. When no suitable vocabulary exists, we use BLIP captions grounded in the images. For VisDiffBench, we could not find an online vocabulary that covers its fine-grained and image-specific differences, such as ankle vs.\ knee-high boots, so we construct the pool from captions following common practice. For DTD, a fixed texture lexicon generated with a single LLM prompt is reused across all pairs, with CCDiff operating on it unchanged. There is therefore no universal recipe, and candidate-pool design remains task-specific, with the goal of covering the possible differences between the pairs of interest.

\paragraph{Alternative Candidate Generator} To test whether the performance gain depends on BLIP-2, we evaluate a candidate pool generated by LLaVA-1.5 and compare CCDiff against VisDiff under the same LLaVA-based proposer. As shown in Table~\ref{tab:llava_candidate_pool}, CCDiff outperforms VisDiff by a wide margin on every split, most notably on Hard, where it achieves 0.57 Acc@1 compared to 0.28. This result further confirms that the gain comes from the inverse-CCA discovery and ranking mechanism rather than a particular captioning model, and that CCDiff improves over VisDiff with either BLIP-2 or LLaVA-generated candidates. Both methods perform somewhat worse with the LLaVA pool than with BLIP-2, suggesting that BLIP-2 captions are better suited as a candidate source for this task. The result is also consistent with CCDiff showing larger improvements in settings with subtler differences or noisier candidate captions, such as MetaShift.

\begin{table}[t]
\caption{Comparison of VisDiff and CCDiff using the same LLaVA-1.5-generated candidate pool on VisDiffBench.}
\label{tab:llava_candidate_pool}
\centering
\setlength{\tabcolsep}{2pt}
\begin{small}
\resizebox{\columnwidth}{!}{%
\begin{tabular}{lllcccccc}
\toprule
Method & Proposer & Ranker &
\multicolumn{2}{c}{Easy} &
\multicolumn{2}{c}{Medium} &
\multicolumn{2}{c}{Hard} \\
\cmidrule(lr){4-5} \cmidrule(lr){6-7} \cmidrule(lr){8-9}
& & & Acc@1 & Acc@5 & Acc@1 & Acc@5 & Acc@1 & Acc@5 \\
\midrule
VisDiff & Image (LLaVA-1.5) & Feature (CLIP) & 0.71 & 0.81 & 0.39 & 0.49 & 0.28 & 0.43 \\
CCDiff & Image (LLaVA-1.5) & inverse-CCA & \textbf{0.92} & \textbf{0.97} & \textbf{0.73} & \textbf{0.77} & \textbf{0.57} & \textbf{0.65} \\
\bottomrule
\end{tabular}}
\end{small}
\vspace{-3mm}
\end{table}

\paragraph{Noisy Candidate Pools} To stress-test the candidate pool directly, we construct two pools with very different signal-to-noise ratios: a small noisy pool with 50 total candidates, including only 10 true difference concepts, and a large noisy pool with 18{,}000 total candidates, including only 20--30 true difference concepts, with the remaining candidates serving as random distractors. As shown in Table~\ref{tab:noisy_candidate_pool}, CCDiff remains robust even when the true concepts form a small fraction of the pool. As described in Section~\ref{subsec:candidate-concept-selection}, before inverse-CCA and final ranking, each concept is scored by its average CLIP similarity to its own set's images, and only the top-$k=20$ concepts are retained for each set. Random distractors have no systematic relationship to a given image set and therefore receive low, noise-like relevance scores, while true difference concepts are grounded in the images and consistently score higher. This filtering prevents CCDiff from being overwhelmed by scale. The large noisy pool performs slightly better than the small noisy pool because its larger set of candidates gives more opportunities for a true concept or a close paraphrase to survive selection.

\begin{table}[t]
\caption{Effect of candidate-pool quality and scale on CCDiff. Results are reported as Acc@1 and Acc@5 across VisDiffBench difficulty levels.}
\label{tab:noisy_candidate_pool}
\centering
\setlength{\tabcolsep}{3pt}
\begin{small}
\makebox[\columnwidth][c]{%
\begin{tabular}{lcccccc}
\toprule
Candidate Pool &
\multicolumn{2}{c}{Easy} &
\multicolumn{2}{c}{Medium} &
\multicolumn{2}{c}{Hard} \\
\cmidrule(lr){2-3} \cmidrule(lr){4-5} \cmidrule(lr){6-7}
& Acc@1 & Acc@5 & Acc@1 & Acc@5 & Acc@1 & Acc@5 \\
\midrule
Small noisy (50, 10 differences) & 0.93 & 0.97 & 0.67 & 0.76 & 0.60 & 0.74 \\
Large noisy (18{,}000, 20--30 differences) & \textbf{0.97} & \textbf{1.00} & 0.69 & 0.81 & 0.65 & 0.77 \\
Default clean BLIP-2 & 0.96 & 0.99 & \textbf{0.76} & \textbf{0.86} & \textbf{0.70} & \textbf{0.79} \\
\bottomrule
\end{tabular}}
\end{small}
\vspace{-3mm}
\end{table}

\paragraph{Coverage Limitation} Although the initial candidate pool is shared, the pool is filtered independently for each set, so opposing concepts are not guaranteed to be retained in both set-specific pools. No ranking method can recover a distinguishing concept that is absent from the candidate pool. The recall and oracle results therefore establish strong empirical coverage for the tested VisDiffBench pools rather than a universal coverage guarantee.

\section{Ablation Study}
\label{app:ablation_study}
\paragraph{Kernel Choice} As shown in Table~\ref{tab:visdiffbench}, the polynomial and Gaussian kernel variants of CCDiff show strong, consistent performance across all difficulty levels (e.g., achieving 89\% and 94\% Acc@1 on the Easy split, 68\% and 74\% on Medium, and 60\% and 62\% on Hard, respectively). The close performance across kernel choices (linear, polynomial, Gaussian) suggests that the core inverse-CCA framework is stable and not overly sensitive to specific similarity metrics. This empirical result suggests that the discriminative directions for set-level discovery in CLIP embedding space are well captured by linear correlations, and the least-correlated directions identified by CCDiff represent robust semantic axes that do not require complex non-linear projections.

\paragraph{Ranker Ablation} To isolate the contribution of inverse-CCA as a ranking module, we compare two configurations: (1) \textit{VisDiff}: GPT-4V proposals with CLIP ranking, and (2) \textit{CCDiff (ablation)}: GPT-4V proposals with inverse-CCA ranking. As shown in Table~\ref{tab:ablation}, the CCDiff ranker achieves comparable performance on Easy and Medium splits, and notably improves on Hard (0.64 vs.\ 0.57 Acc@1), suggesting that inverse-CCA better captures subtle, fine-grained differences.

\paragraph{Pairing Stability} To construct cross-set pairs for CCA, we use modulo-based pairing, which satisfies CCA's requirement of equal sample sizes without imposing semantic alignment between individual image--text pairs. Since inverse-CCA captures global distributional structure across the two views rather than instance-level correspondences, the recovered directions remain stable across different pairings. Across 5 runs with different random modulo pairings, we observe consistent performance: Easy (Acc@1: $0.96 \pm 0.01$, Acc@5: $0.99 \pm 0.01$), Medium (Acc@1: $0.76 \pm 0.01$, Acc@5: $0.86 \pm 0.02$), and Hard (Acc@1: $0.70 \pm 0.01$, Acc@5: $0.79 \pm 0.01$), confirming robustness to the specific pairing heuristic.

\begin{table}[t]
\caption{Ablation study comparing VisDiff and CCDiff (GPT-4V proposals + 
inverse-CCA ranker) on VisDiffBench across difficulty levels.}
\label{tab:ablation}
\centering
\setlength{\tabcolsep}{3pt}
\begin{small}
\makebox[\columnwidth][c]{%
\begin{tabular}{lcccccc}
\toprule
Method &
\multicolumn{2}{c}{Easy} &
\multicolumn{2}{c}{Medium} &
\multicolumn{2}{c}{Hard} \\
\cmidrule(lr){2-3} \cmidrule(lr){4-5} \cmidrule(lr){6-7}
& Acc@1 & Acc@5 & Acc@1 & Acc@5 & Acc@1 & Acc@5 \\
\midrule
VisDiff & \textbf{0.95} & \textbf{1.00} & \textbf{0.75} & \textbf{0.87} & 0.57 & 0.74 \\
CCDiff  & 0.91 & 0.97 & 0.71 & 0.83 & \textbf{0.64} & \textbf{0.79} \\
\bottomrule
\end{tabular}}
\end{small}
\vspace{-3mm}
\end{table}

\paragraph{Matched Candidate-Pool Ranking Baselines} To isolate whether the performance gain comes from inverse-CCA rather than the candidate pool or CLIP features, we compare four methods using the same candidate pool and CLIP features, changing only the ranking rule. As shown in Table~\ref{tab:matched_pool_ranker_ablation}, CCDiff matches or outperforms the three CLIP-based baselines on every split, with the widest margin on Hard. On Easy, the differences are obvious, so simple CLIP similarity is sufficient and the baselines remain competitive. On Hard, where the two sets overlap most, the baseline Acc@1 scores drop to 0.34, 0.56, and 0.56, while CCDiff remains at 0.70. The CLIP-only baseline ranks candidates by average CLIP similarity, the mean-similarity-difference baseline uses the difference in average CLIP similarity between the two sets, and the centroid-difference baseline uses the difference between their CLIP centroids. These baselines summarize the sets through average or centroid differences, whereas inverse-CCA uses the image--text cross-set correlations of both sets, capturing how the two distributions relate rather than only their average gap. By selecting the least-correlated canonical directions, inverse-CCA suppresses attributes shared by both sets and isolates the set-specific difference, providing the strongest benefit on the Hard split. Since the candidate pool and CLIP features are shared across all four methods, this gain comes from the ranking rather than candidate quality.

\begin{table}[t]
\caption{Matched candidate-pool ranking comparison on VisDiffBench. All methods use the same candidate pool and CLIP features, changing only the ranking rule.}
\label{tab:matched_pool_ranker_ablation}
\centering
\setlength{\tabcolsep}{3pt}
\begin{small}
\makebox[\columnwidth][c]{%
\begin{tabular}{lcccccc}
\toprule
Ranker &
\multicolumn{2}{c}{Easy} &
\multicolumn{2}{c}{Medium} &
\multicolumn{2}{c}{Hard} \\
\cmidrule(lr){2-3} \cmidrule(lr){4-5} \cmidrule(lr){6-7}
& Acc@1 & Acc@5 & Acc@1 & Acc@5 & Acc@1 & Acc@5 \\
\midrule
CLIP-only & \textbf{0.96} & \textbf{0.99} & \textbf{0.76} & 0.83 & 0.34 & 0.70 \\
Mean-sim diff & 0.47 & 0.89 & 0.67 & 0.81 & 0.56 & 0.76 \\
Centroid diff & 0.79 & 0.95 & 0.67 & 0.81 & 0.56 & 0.76 \\
CCDiff (inverse-CCA) & \textbf{0.96} & \textbf{0.99} & \textbf{0.76} & \textbf{0.86} & \textbf{0.70} & \textbf{0.79} \\
\bottomrule
\end{tabular}}
\end{small}
\vspace{-3mm}
\end{table}

\paragraph{CCA Projection and Selection Variants} Standard CCA without inverse projection, forward-CCA-only scoring, and selection of the most-correlated directions reduce to the same variant in our implementation, which ranks candidates using the most-correlated rather than the least-correlated directions. We evaluate this variant alongside PLS and PCA using the same candidate pool and CLIP features, as shown in Table~\ref{tab:inverse_cca_variant_ablation}. The PCA baseline uses PCA with LDA and Lasso because plain PCA is unsupervised and does not identify which directions separate the two sets. LDA provides the discriminative direction and Lasso selects the contributing components, giving PCA a fair and competitive form rather than treating it as purely unsupervised.

Inverse-CCA outperforms every alternative on all splits, with the widest margin on Hard. Selecting the most-correlated directions collapses on Hard to 0.19 Acc@1 because these directions emphasize what the two sets share rather than what differs, demonstrating the contribution of the inverse, least-correlation selection. PLS maximizes covariance rather than correlation, so its least directions are dominated by low-variance noise, leading to weaker performance across all splits. PCA also underperforms because its projection is learned from the images alone and does not capture the image--text cross-set signal. In contrast, changing the inverse-CCA kernel has a comparatively small effect across the linear, polynomial, and Gaussian variants in Table~\ref{tab:visdiffbench}. Since the candidate pool and CLIP features are identical across all variants, these results support attributing the gain to the inverse selection and its back-projection to concepts rather than the pool, showing that the inverse-CCA mechanism is not interchangeable with the alternative linear latent-space analyses evaluated here.

\begin{table}[t]
\caption{Comparison of inverse-CCA with alternative projection and component-selection variants on VisDiffBench. All variants use the same candidate pool and CLIP features.}
\label{tab:inverse_cca_variant_ablation}
\centering
\setlength{\tabcolsep}{3pt}
\begin{small}
\makebox[\columnwidth][c]{%
\begin{tabular}{lcccccc}
\toprule
Variant &
\multicolumn{2}{c}{Easy} &
\multicolumn{2}{c}{Medium} &
\multicolumn{2}{c}{Hard} \\
\cmidrule(lr){2-3} \cmidrule(lr){4-5} \cmidrule(lr){6-7}
& Acc@1 & Acc@5 & Acc@1 & Acc@5 & Acc@1 & Acc@5 \\
\midrule
Most-correlated (standard / forward CCA) & 0.84 & 0.95 & 0.61 & 0.77 & 0.19 & 0.33 \\
PLS & 0.65 & 0.86 & 0.57 & 0.72 & 0.53 & 0.66 \\
PCA (+ LDA + Lasso) & 0.62 & 0.93 & 0.53 & 0.76 & 0.50 & 0.66 \\
CCDiff (inverse-CCA) & \textbf{0.96} & \textbf{0.99} & \textbf{0.76} & \textbf{0.86} & \textbf{0.70} & \textbf{0.79} \\
\bottomrule
\end{tabular}}
\end{small}
\vspace{-3mm}
\end{table}

\paragraph{Weighting Parameter Sensitivity} We evaluate $\alpha \in \{0.0, 0.3, 0.5, 0.7, 1.0\}$ on VisDiffBench, with Acc@1 and Acc@5 reported in Table~\ref{tab:alpha_sensitivity}. Setting $\alpha = 0.0$ uses only inverse correlation and performs worst across all reported metrics, with Easy Acc@1 decreasing from 0.96 at $\alpha = 0.3$ to 0.68 and Hard Acc@1 decreasing from 0.70 to 0.46. This result shows that the within-set similarity term acts as a relevance filter that suppresses rare or noisy concepts, keeping only concepts that are genuinely representative of the set and ensuring that a top-ranked concept is not only distinctive but also present in the set. Across the tested values in the range $\alpha \in [0.3, 1.0]$, performance forms a broad, flat plateau, showing that CCDiff is relatively insensitive to the exact value and that these settings are equally competitive. This flat plateau may arise because VisDiffBench is curated and the candidate concept pool has high coverage, allowing inverse-CCA discovery to produce a high-quality set of distinctive candidates for which within-set similarity is often sufficient for final ordering. We hypothesize that the inverse-correlation term may provide greater benefit in noisier or less clearly separated settings, although further evaluation is needed to test this hypothesis. The weighting parameter affects only the final ranking, while inverse-CCA performs candidate discovery for every value of $\alpha$, so at $\alpha = 1.0$ the final ordering uses only within-set similarity but remains restricted to candidates discovered by inverse-CCA. We keep $\alpha = 0.3$ so the final ranking retains an explicit distinctiveness signal while the similarity term filters out noise, at negligible cost relative to the broad plateau. This empirical value is used unchanged across VisDiffBench, MetaShift, MIMIC-CXR, and BREEDS, with no per-dataset tuning and no different setting for general vision and medical images. We recommend $\alpha = 0.3$ or $0.5$ to retain an explicit balance between within-set representativeness and cross-set distinctiveness while avoiding dataset-specific tuning. This insensitivity is practically useful because set difference captioning tasks often lack a validation split.

\begin{table}[t]
\caption{Sensitivity of CCDiff to the weighting parameter $\alpha$ on VisDiffBench. Results are reported as Acc@1 and Acc@5 across difficulty levels.}
\label{tab:alpha_sensitivity}
\centering
\setlength{\tabcolsep}{3pt}
\begin{small}
\makebox[\columnwidth][c]{%
\begin{tabular}{lcccccc}
\toprule
$\alpha$ &
\multicolumn{2}{c}{Easy} &
\multicolumn{2}{c}{Medium} &
\multicolumn{2}{c}{Hard} \\
\cmidrule(lr){2-3} \cmidrule(lr){4-5} \cmidrule(lr){6-7}
& Acc@1 & Acc@5 & Acc@1 & Acc@5 & Acc@1 & Acc@5 \\
\midrule
$0.0$ & 0.68 & 0.98 & 0.50 & 0.77 & 0.46 & 0.71 \\
$0.3$ & 0.96 & \textbf{0.99} & 0.76 & \textbf{0.86} & 0.70 & \textbf{0.79} \\
$0.5$ & 0.96 & \textbf{0.99} & \textbf{0.79} & \textbf{0.86} & 0.71 & \textbf{0.79} \\
$0.7$ & \textbf{0.97} & \textbf{0.99} & 0.78 & \textbf{0.86} & \textbf{0.72} & \textbf{0.79} \\
$1.0$ & \textbf{0.97} & \textbf{0.99} & 0.78 & \textbf{0.86} & \textbf{0.72} & \textbf{0.79} \\
\bottomrule
\end{tabular}}
\end{small}
\vspace{-3mm}
\end{table}

\subsection{Controlled Synthetic Example}
\label{app:controlled_synthetic_example}

Empirical results on set difference captioning benchmarks do not fully quantify the need to balance distinctiveness and similarity in the final ranking because these benchmarks are curated to feature fully separable differences. For example, VisDiffBench includes a comparison between ``people practicing yoga in a mountainous setting'' (Set A) and ``people meditating in a mountainous setting'' (Set B). Since the only fully separable difference for Set A is ``yoga'', most candidates in the pool are already related to yoga through inverse-CCA discovery, allowing CLIP similarity to readily rank a correct candidate at top-1.

In more complex settings, differences may arise from multiple and partially overlapping aspects. To demonstrate this setting, we use Stable Diffusion 3.5 Large to construct a controlled synthetic dataset in which each image combines a foreground concept, yoga or meditation, with a background concept, mountain or grass. Each set contains 100 images, with the foreground and background concepts sampled independently according to the distributions in Table~\ref{tab:controlled_synthetic_composition}. The background concept is strongly imbalanced across the two sets, while the foreground concept is only mildly imbalanced. Consequently, the background represents the stronger and more distinctive difference, whereas the foreground is a weaker discriminator.

\begin{table}[t]
\caption{Composition of the controlled synthetic image sets. Foreground and background concepts are sampled independently.}
\label{tab:controlled_synthetic_composition}
\centering
\setlength{\tabcolsep}{4pt}
\begin{small}
\begin{tabular}{lccccc}
\toprule
& & \multicolumn{2}{c}{Foreground} & \multicolumn{2}{c}{Background} \\
\cmidrule(lr){3-4} \cmidrule(lr){5-6}
Image Set & Images & Yoga & Meditation & Mountain & Grass \\
\midrule
Set A & 100 & 60\% & 40\% & 90\% & 10\% \\
Set B & 100 & 40\% & 60\% & 10\% & 90\% \\
\bottomrule
\end{tabular}
\end{small}
\vspace{-3mm}
\end{table}

To isolate the effect of the inverse-correlation metric in the final ranking, we use the controlled candidate vocabulary ``practicing yoga'', ``meditation'', ``mountain'', and ``grass'' instead of BLIP-2 captions, eliminating candidate-generation quality and coverage as confounding factors. We evaluate which concepts are more true for Set A than Set B, prefixing every candidate with ``an image of'' when computing its CLIP text embedding. As shown in Table~\ref{tab:controlled_synthetic_ranking}, CLIP similarity ranks ``practicing yoga'' first and ``mountain'' second, even though mountain represents the stronger and more distinctive difference. This occurs because CLIP tends to assign higher similarity to salient foreground subjects than to background elements, irrespective of the actual difference between the sets. Furthermore, CLIP assigns relatively high similarity to both yoga and meditation images for the yoga concept because they share similar visual patterns.

In contrast, inverse correlation ranks ``mountain'' as the top-1 difference concept and ``practicing yoga'' second. When multiple candidates are valid, similarity alone can therefore be suboptimal because of its bias toward prominent foreground concepts and its difficulty in distinguishing fine-grained visual details. Inverse correlation addresses this limitation by explicitly accounting for the contrast between sets.

\begin{table}[t]
\caption{Observed top-1 and top-2 rankings for concepts that are more true for Set A than Set B in the controlled synthetic example.}
\label{tab:controlled_synthetic_ranking}
\centering
\setlength{\tabcolsep}{6pt}
\begin{small}
\begin{tabular}{lcc}
\toprule
Ranking Signal & Top-1 & Top-2 \\
\midrule
CLIP similarity & \emph{practicing yoga} & \emph{mountain} \\
Inverse correlation & \emph{mountain} & \emph{practicing yoga} \\
\bottomrule
\end{tabular}
\end{small}
\vspace{-3mm}
\end{table}

\section{Additional Details on MetaShift}
\label{app:metashift}
MetaShift~\citep{liang2022metashiftdatasetdatasetsevaluating} is a large-scale and diverse collection of image subsets constructed from Visual Genome, where each subset represents a specific object class in a particular context (e.g., \textit{birds(water)}, \textit{banana(bowl)}). This dataset is significantly noisier~\citep{VisDiff} and less curated than VisDiffBench, making it a challenging testbed for generalization. The full dataset contains thousands of subsets across hundreds of object classes.

\subsection{Dataset Preparation}
\paragraph{Dataset} We construct 1,379 paired sets by pairing intra-class subsets with 100 images each (e.g., \textit{birds(water)} vs.\ \textit{birds(sky)}, \textit{banana(bowl)} vs.\ \textit{banana(table)}), representing a $7\times$--$8\times$ increase in scale over VisDiffBench. The pairs span differences from prominent to subtle, covering a wide range of visual contexts. We retain only subsets with at least 100 images to ensure sufficient visual diversity within each set. Subsets are grouped by object class and up to 5 random intra-class pairs are sampled per class. These paired sets span a wide range of object classes and visual contexts. For each set, exactly 100 images are sampled per subset.

\subsection{Implementation Details}
All experimental settings are identical to VisDiffBench (Section~\ref{sec:Experimental Settings}): BLIP-2 for candidate concept generation with the prompt \textit{``Describe this image in detail,''} and GPT-4 for evaluation, using the same scoring rubric (perfect/partial/no match). The ground-truth difference for each pair is derived from their respective subset names.

\subsection{Results}
As shown in Table~\ref{tab:metashift}, CCDiff outperforms VisDiff on Acc@1 by approximately 33\% relatively (0.32 vs.\ 0.24) while achieving equal Acc@5 (0.46), despite the increased scale and noise. The lower absolute performance of both methods reflects the weaker semantic separation and higher noise inherent to MetaShift~\citep{VisDiff}, making the task inherently more challenging than VisDiffBench. These results demonstrate that CCDiff generalizes to larger and less curated settings.

\begin{figure*}[t]
\centering
\includegraphics[width=\linewidth]{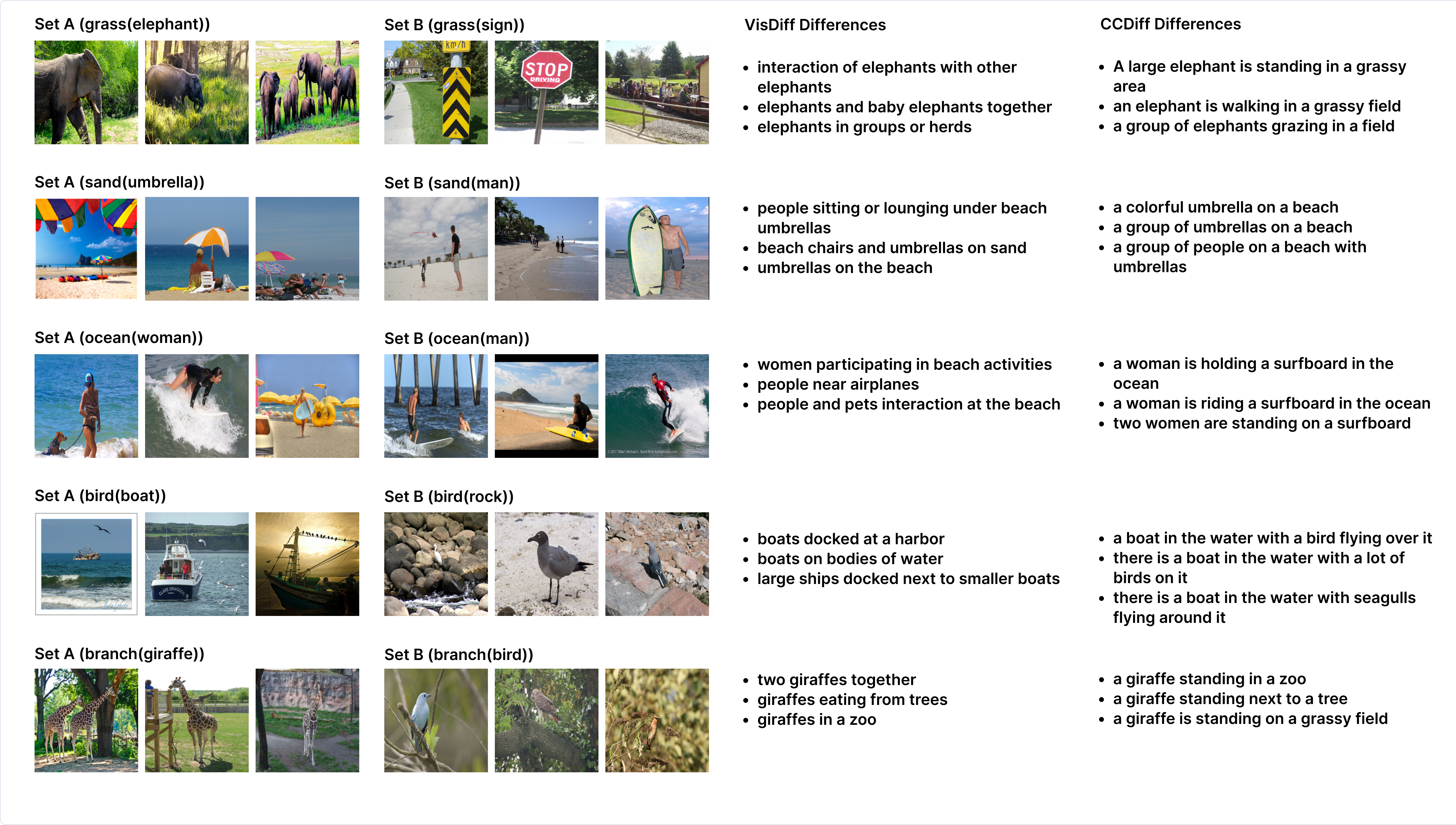}
\caption{Qualitative examples from MetaShift, comparing differences 
discovered by VisDiff and CCDiff for representative intra-class image-set 
pairs.}
\label{fig:metashift_qualitative}
\end{figure*}

\paragraph{Qualitative Examples of MetaShift} Figure~\ref{fig:metashift_qualitative} presents qualitative examples from MetaShift, comparing differences discovered by VisDiff and CCDiff across representative intra-class paired sets, revealing two consistent observations. First, both CCDiff and VisDiff outputs occasionally retain shared context alongside true differences, a behavior inherent to both methods. Second, the shared context retained by CCDiff is distributional, reflecting visual patterns present across the full image set (e.g., the grassland context in \textit{grass(elephant)} vs.\ \textit{grass(sign)}). In contrast, the shared context in VisDiff outputs tends to reflect salient but non-discriminative intra-set attributes (e.g., ``elephants and baby elephants together''), which may not be representative of the broader image distribution.
  
\section{Additional Details on MIMIC‑CXR}
\label{app:mimic}
MIMIC‑CXR~\citep{Johnson2019} is a publicly available dataset of 377,110 chest X‑rays associated with 227,827 imaging studies, each accompanied by free‑text radiology reports (findings and impressions). We construct an evaluation benchmark similar to VisDiffBench from the MIMIC‑CXR‑JPG dataset~\citep{johnson2019mimiccxrjpglargepubliclyavailable}.

\subsection{Dataset Preparation}
\paragraph{Image Set Definitions} From a publicly available HuggingFace subset of approximately 30,000 images, we define 26 clinically meaningful image sets corresponding to distinct radiological patterns (Table~\ref{tab:set-definitions}). These sets were derived from common chest X‑ray findings described in radiology reports and validated for visual distinctness. 

\begin{figure*}[t]
\centering
\includegraphics[width=\linewidth]{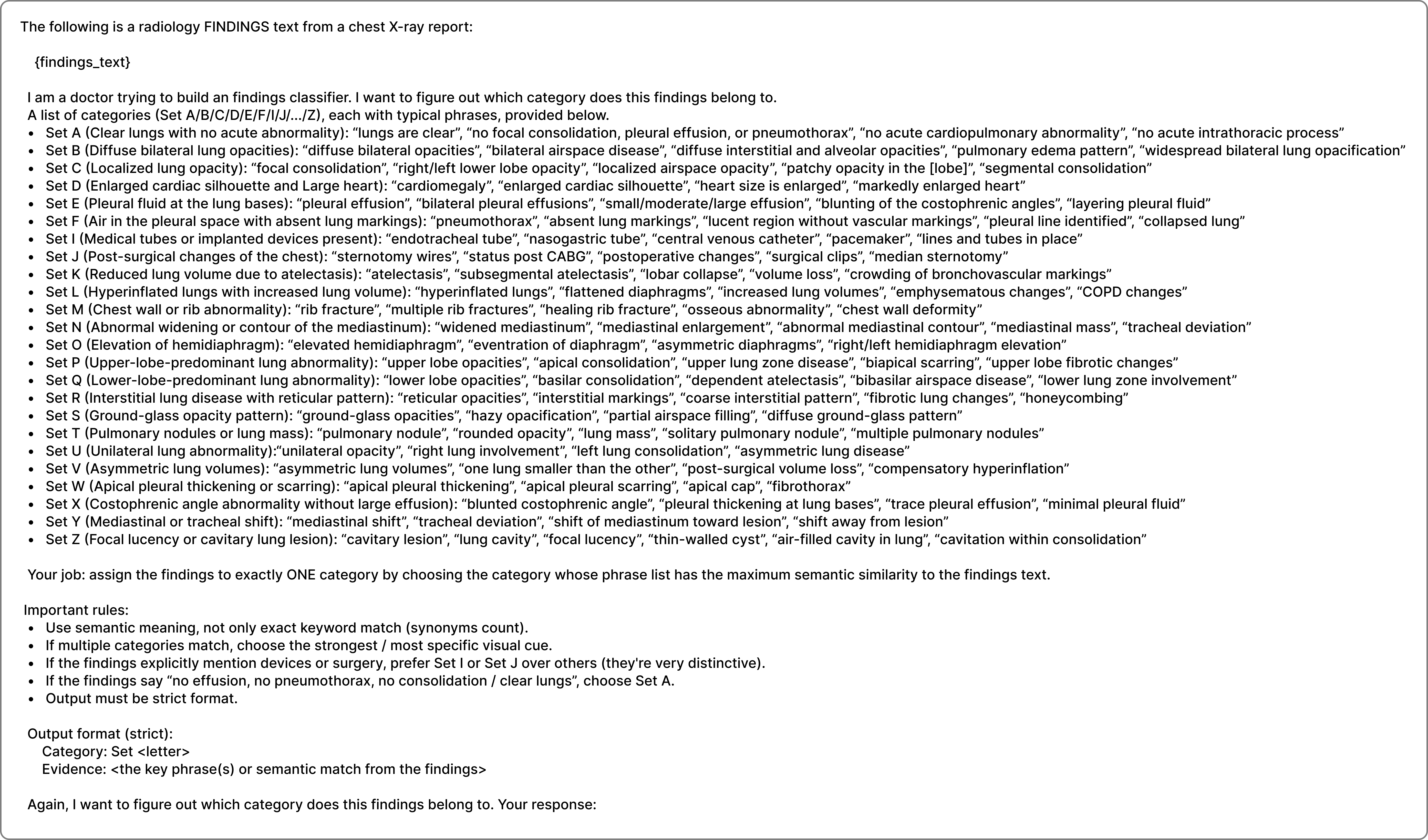}
\caption{Prompt used to assign each chest X‑ray image to one of the 26 clinical sets.}
\label{fig:set-assign}
\end{figure*}

\paragraph{Image to Set Assignment} Each image is assigned to exactly one set based on the semantic similarity between its radiology findings and the set definitions in Table~\ref{tab:set-definitions}.  We use GPT‑4 with a structured prompt that instructs the model to select the single best‑matching set according to clinical descriptions.  The prompt includes: (1) the radiology findings text, (2) the list of set definitions with example phrases, and (3) explicit rules to prioritize specificity and visual distinctness. The model outputs a set label along with supporting evidence; this approach ensures assignments are grounded in clinical semantics. The full prompt is shown in Figure~\ref{fig:set-assign}. After assignment, we balance each set to 40 images by random sampling. Two sets (S and V) had fewer than 40 images and are discarded, leaving 24 balanced sets.

\begin{figure*}[t]
\small
\centering
\includegraphics[width=\linewidth]{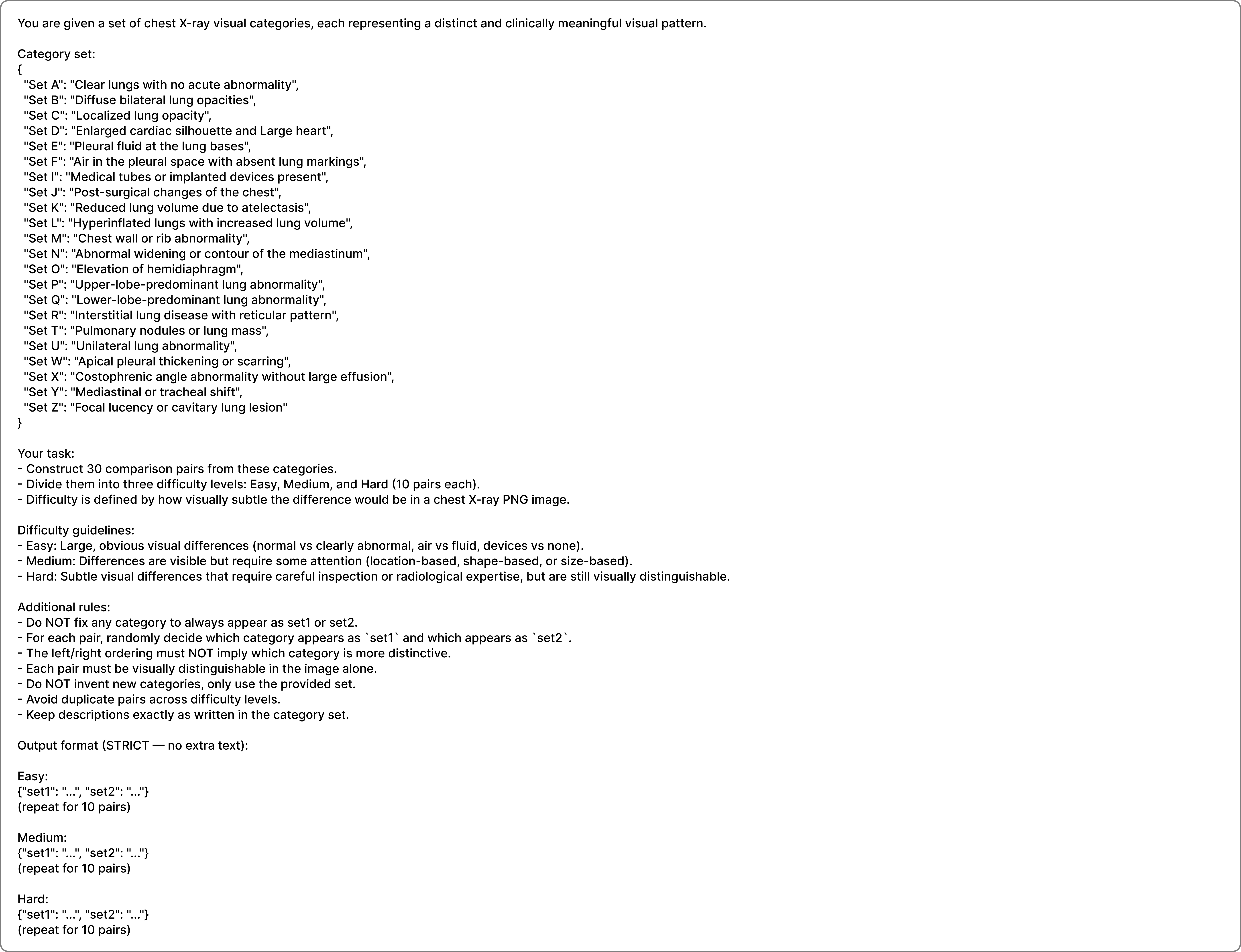}
\caption{Prompt used to generate 30 paired-sets (10 easy, 10 medium, 10 hard), such that each pair is visually distinguishable.}
\label{fig:create-pairs}
\end{figure*}

\paragraph{Set Pair Construction} From the 24 balanced sets, we generate 30 paired-sets (10 easy, 10 medium, 10 hard) using a  GPT‑4 prompt that explicitly defines difficulty in terms of visual subtlety on chest X‑rays:
\begin{itemize}
    \item \textbf{Easy:} Large, obvious differences (e.g., normal vs. clearly abnormal, devices vs. none).
    \item \textbf{Medium:} Location‑ or shape‑based differences.
    \item \textbf{Hard:} Subtle distinctions requiring careful inspection or radiological expertise.
\end{itemize}
The full prompt is shown in Figure~\ref{fig:create-pairs}, and the resulting 30 paired-sets are listed in Table~\ref{tab:set-pairs}.

\paragraph{Implementation Details} We use CXR‑CLIP~\citep{You_2023} (SwinTiny backbone) for image and text embeddings, which is pretrained on MIMIC‑CXR. Candidate concepts are generated by a BLIP model (Salesforce/blip‑image‑captioning‑large) that has been finetuned on MIMIC‑CXR to produce radiology‑style captions. All other components (candidate concept selection, inverse‑CCA, and scoring) use the same hyperparameters as in the VisDiffBench experiments (Section~\ref{sec:Experimental Settings}). Both CCDiff and VisDiff are evaluated using the same domain-adapted models. The generated difference descriptions are evaluated by GPT‑4 following the same scoring rubric as VisDiffBench~\citep{VisDiff} (perfect/partial/no match). The ground‑truth difference for each pair is the textual description of the two sets (e.g., ``Clear lungs with no acute abnormality'' vs. ``Pleural fluid at the lung bases'').

\paragraph{Results} As shown in Table~\ref{tab:mimic_results}, CCDiff outperforms VisDiff across all difficulty splits, achieving Acc@1 scores of 73\%, 68\%, and 42\% on Easy, Medium, and Hard, respectively.

\paragraph{Model Dependence} The overall accuracy of both methods is influenced by the quality of the underlying models used for representation and caption generation. In particular, both CCDiff and VisDiff rely on a BLIP model fine-tuned on MIMIC-CXR and a pretrained CXR-CLIP model for embedding extraction, and limitations in these components directly propagate to the quality of the discovered differences and the resulting evaluation accuracy.

\begin{table}[t]
\centering
\small
\caption{The 26 clinical image-sets used in the MIMIC‑CXR benchmark.}
\label{tab:set-definitions}
\begin{tabular}{lp{0.4\textwidth}}
\toprule
\textbf{Set} & \textbf{Description} \\
\midrule
A & Clear lungs with no acute abnormality \\
B & Diffuse bilateral lung opacities \\
C & Localized lung opacity \\
D & Enlarged cardiac silhouette and Large heart \\
E & Pleural fluid at the lung bases \\
F & Air in the pleural space with absent lung markings \\
I & Medical tubes or implanted devices present \\
J & Post‑surgical changes of the chest \\
K & Reduced lung volume due to atelectasis \\
L & Hyperinflated lungs with increased lung volume \\
M & Chest wall or rib abnormality \\
N & Abnormal widening or contour of the mediastinum \\
O & Elevation of hemidiaphragm \\
P & Upper‑lobe‑predominant lung abnormality \\
Q & Lower‑lobe‑predominant lung abnormality \\
R & Interstitial lung disease with reticular pattern \\
S & Ground-glass opacity pattern \\
T & Pulmonary nodules or lung mass \\
U & Unilateral lung abnormality \\
V & Asymmetric lung volumes \\
W & Apical pleural thickening or scarring \\
X & Costophrenic angle abnormality without large effusion \\
Y & Mediastinal or tracheal shift \\
Z & Focal lucency or cavitary lung lesion \\
\bottomrule
\end{tabular}
\end{table}

\begin{figure*}[t]
\centering
\includegraphics[width=\linewidth]{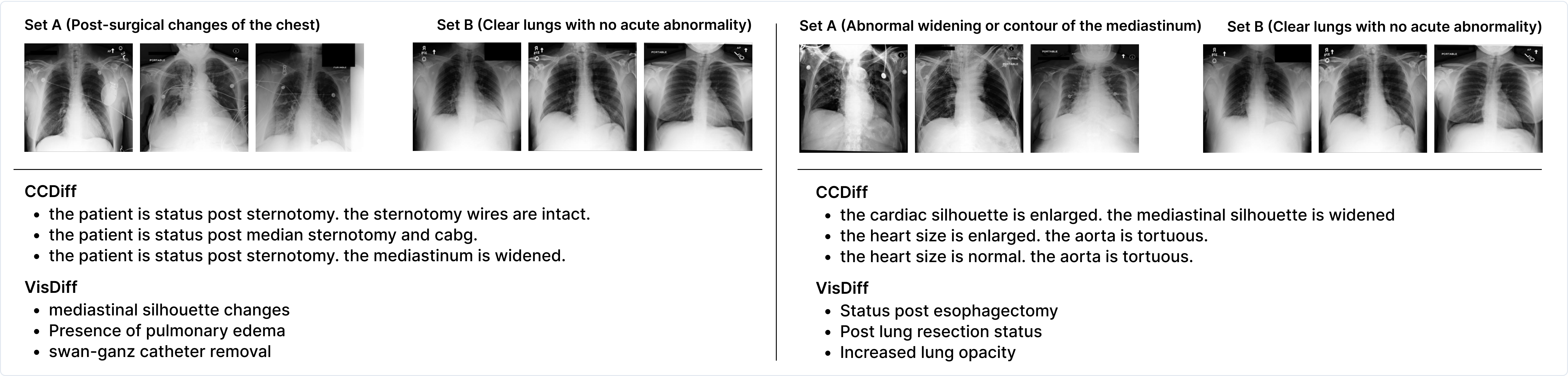}
\caption{Qualitative comparison between CCDiff and VisDiff on two MIMIC‑CXR set pairs (left: easy, right: medium). CCDiff discovers clinically relevant distinctions (e.g., ``post sternotomy'', ``silhouette enlargement''), while VisDiff generates less precise descriptions.}
\label{fig:mimic_qualitative}
\end{figure*}

\begin{table}[t]
\centering
\small
\caption{The 30 paired-sets used for evaluation, grouped by difficulty level.}
\label{tab:set-pairs}
\setlength{\tabcolsep}{3pt}
\begin{tabular}{l p{0.39\textwidth} p{0.39\textwidth}}
\toprule
\textbf{Difficulty} & \textbf{Set-1} & \textbf{Set-2} \\
\midrule
\multirow{10}{*}{Easy}
& Enlarged cardiac silhouette and Large heart & Clear lungs with no acute abnormality \\
& Clear lungs with no acute abnormality & Diffuse bilateral lung opacities \\
& Chest wall or rib abnormality & Clear lungs with no acute abnormality \\
& Clear lungs with no acute abnormality & Air in the pleural space with absent lung markings \\
& Localized lung opacity & Diffuse bilateral lung opacities \\
& Clear lungs with no acute abnormality & Pleural fluid at the lung bases \\
& Clear lungs with no acute abnormality & Medical tubes or implanted devices present \\
& Post‑surgical changes of the chest & Clear lungs with no acute abnormality \\
& Clear lungs with no acute abnormality & Hyperinflated lungs with increased lung volume \\
& Pleural fluid at the lung bases & Air in the pleural space with absent lung markings \\
\midrule
\multirow{10}{*}{Medium}
& Clear lungs with no acute abnormality & Localized lung opacity \\
& Diffuse bilateral lung opacities & Unilateral lung abnormality \\
& Lower‑lobe‑predominant lung abnormality & Clear lungs with no acute abnormality \\
& Upper‑lobe‑predominant lung abnormality & Clear lungs with no acute abnormality \\
& Clear lungs with no acute abnormality & Reduced lung volume due to atelectasis \\
& Mediastinal or tracheal shift & Clear lungs with no acute abnormality \\
& Clear lungs with no acute abnormality & Elevation of hemidiaphragm \\
& Pleural fluid at the lung bases & Costophrenic angle abnormality without large effusion \\
& Pulmonary nodules or lung mass & Clear lungs with no acute abnormality \\
& Abnormal widening or contour of the mediastinum & Clear lungs with no acute abnormality \\
\midrule
\multirow{10}{*}{Hard}
& Lower‑lobe‑predominant lung abnormality & Localized lung opacity \\
& Lower‑lobe‑predominant lung abnormality & Upper‑lobe‑predominant lung abnormality \\
& Localized lung opacity & Reduced lung volume due to atelectasis \\
& Reduced lung volume due to atelectasis & Elevation of hemidiaphragm \\
& Diffuse bilateral lung opacities & Lower‑lobe‑predominant lung abnormality \\
& Interstitial lung disease with reticular pattern & Diffuse bilateral lung opacities \\
& Upper‑lobe‑predominant lung abnormality & Apical pleural thickening or scarring \\
& Clear lungs with no acute abnormality & Costophrenic angle abnormality without large effusion \\
& Localized lung opacity & Pulmonary nodules or lung mass \\
& Localized lung opacity & Focal lucency or cavitary lung lesion \\
\bottomrule
\end{tabular}
\end{table}

\subsection{Qualitative Examples of MIMIC‑CXR}
\label{app:mimic_qualitative}

The qualitative examples in Figure~\ref{fig:mimic_qualitative} illustrate that, for a pair (post-surgical chest vs.\ clear lungs), CCDiff identifies precise and visually grounded distinctions such as \emph{sternotomy wires} and \emph{widened mediastinum}. In contrast, VisDiff produces more generic descriptions (e.g., \emph{mediastinal silhouette changes}) that lack clinical specificity. Similarly, for another pair (abnormal vs.\ normal mediastinal contour), CCDiff correctly highlights findings such as \emph{enlarged cardiac silhouette} and \emph{tortuous aorta}, while VisDiff suggests unsupported surgical histories (e.g., \emph{status post esophagectomy}) that are not evidenced in the images. This advantage stems from CCDiff incorporating both image and text distributions during difference discovery, ensuring that extracted concepts are grounded in the visual evidence. In contrast, VisDiff relies purely on captions for both proposal and ranking, making it sensitive to caption quality and prone to surfacing descriptions that reflect caption artifacts rather than true visual differences.

\section{ResNet Failure Mode Details}
\label{app:resnet}

\paragraph{Model details} We use the PyTorch pre-trained ResNet-50 and 
ResNet-101 models and the Huggingface \texttt{facebook/detr-resnet-50} 
object detector~\citep{carion2020detr}.

\paragraph{Recovered and novel failure signals} CCDiff successfully 
recovers the \emph{human presence} signal reported by VisDiff, with 
top-ranked differences such as ``a group of people standing around a 
table'' and ``a person standing on a wooden floor''. Beyond this, CCDiff 
highlights a previously unreported failure mode: \emph{scene clutter}, 
captured by descriptions such as ``a lot of junk in a room''.

\paragraph{Quantitative validation} For \emph{human presence}, we select 
classes with a roughly balanced ratio of images with and without detected 
persons and compare classification accuracy on each subset. For 
\emph{scene clutter}, we use the number of detected objects per image as 
a proxy for visual complexity and split images at the median object count. 
As shown in Table~\ref{tab:resnet_failure}, both factors correlate with 
consistent accuracy drops across ResNet-50, ResNet-101, and their 
ensemble. Notably, the clutter effect is larger than the human-presence 
effect (7.4\% vs.\ 2.9\% for ResNet-50), suggesting that scene complexity 
is a stronger, and previously overlooked, predictor of misclassification.

\begin{table}[t]
\caption{Validation of CCDiff-derived ResNet failure hypotheses. Both 
human presence and scene clutter correlate with lower classification 
accuracy. The clutter signal is a novel finding not reported by VisDiff.}
\label{tab:resnet_failure}
\centering
\setlength{\tabcolsep}{3pt}
\begin{small}
\makebox[\columnwidth][c]{%
\begin{tabular}{lcccc}
\toprule
& \multicolumn{2}{c}{Human Presence} & \multicolumn{2}{c}{Scene Clutter} \\
\cmidrule(lr){2-3} \cmidrule(lr){4-5}
Model & w/ Person & w/o Person & Cluttered & Simple \\
\midrule
ResNet-50  & 66.60\% & 69.49\% & 67.39\% & 74.82\% \\
ResNet-101 & 68.16\% & 71.39\% & 68.87\% & 76.45\% \\
Ensemble   & 73.94\% & 76.63\% & 74.43\% & 81.12\% \\
\bottomrule
\end{tabular}}
\end{small}
\vspace{-3mm}
\end{table}

\section{Stable Diffusion Experiment Details}
\label{app:diffusion}
We use the Huggingface models 
\texttt{CompVis/stable-diffusion-v1-4} (SDv1) and 
\texttt{stabilityai/stable-diffusion-2-1} (SDv2) with a guidance scale 
of 7.5. And apply the following negative prompt to both models: ``bad anatomy, bad proportions, blurry, cloned face, cropped, deformed, dehydrated, disfigured, 
duplicate, error, extra arms, extra fingers, extra legs, extra limbs, 
fused fingers, gross proportions, jpeg artifacts, long neck, low quality, 
lowres, malformed limbs, missing arms, missing legs, morbid, mutated 
hands, mutation, mutilated, out of frame, poorly drawn face, poorly drawn 
hands, signature, text, too many fingers, ugly, username, watermark, 
worst quality''.

\paragraph{Pairing} Since there exists a one-to-one mapping between 
$\mathcal{D}_A$ and $\mathcal{D}_B$ through the generation prompt, we 
construct paired sets by grouping images generated from the same prompts. 
Differences are proposed on 1{,}634 PartiPrompts~\citep{yu2022parti} 
images and validated on 10{,}000 unseen 
DiffusionDB~\citep{wang2022diffusiondb} images to confirm generalization 
beyond the proposal prompts.

\paragraph{Cross-dataset transfer} As shown in Table~\ref{tab:sd_cross}, 
the top CCDiff hypotheses: ``strong color contrast'', ``vibrant 
colors'', ``diagram-like images'', ``framed artworks'', and ``single 
centered subjects'', achieve comparable AUROC scores on both 
PartiPrompts and unseen DiffusionDB images. This consistency indicates 
that these differences reflect systematic model-level properties of SDv2 
rather than artifacts of specific generation prompts, providing strong 
evidence for the generalizability of the discovered differences.

\paragraph{Saturation analysis} To quantitatively verify the color 
difference hypothesis, we compute the mean saturation of generated images. SDv2 consistently produces higher saturation 
than SDv1 across both datasets: $100.53$ vs.\ $97.20$ on PartiPrompts 
and $98.03$ vs.\ $93.47$ on DiffusionDB. These results are consistent with VisDiff~\citep{VisDiff} ($112.61$ vs.\ $110.45$ on PartiPrompts and $97.96$ vs.\ $93.49$ on DiffusionDB), confirming that CCDiff reliably captures this systematic color difference.

\paragraph{Edge analysis} Consistent with VisDiff~\citep{VisDiff}, CCDiff 
surfaces the finding that SDv2 generated images tend to contain more 
image frames than SDv1, characterized by white borders consisting of 
thick, straight lines spanning much of the image. To quantify this, we 
employ a Canny edge detector and search for straight white lines in the 
generated images, with a thickness ranging from 5 to 20 pixels and a 
length exceeding 300 pixels (given the image size of $512 \times 512$ 
pixels). Applying this analysis to DiffusionDB images reveals that 13.2\% 
of SDv2 images exhibit such borders, compared to only 5.1\% of SDv1 
images, consistent with the VisDiff finding of 13.6\% vs.\ 5.4\%.

\begin{figure}[t]
\centering
\includegraphics[width=\linewidth]{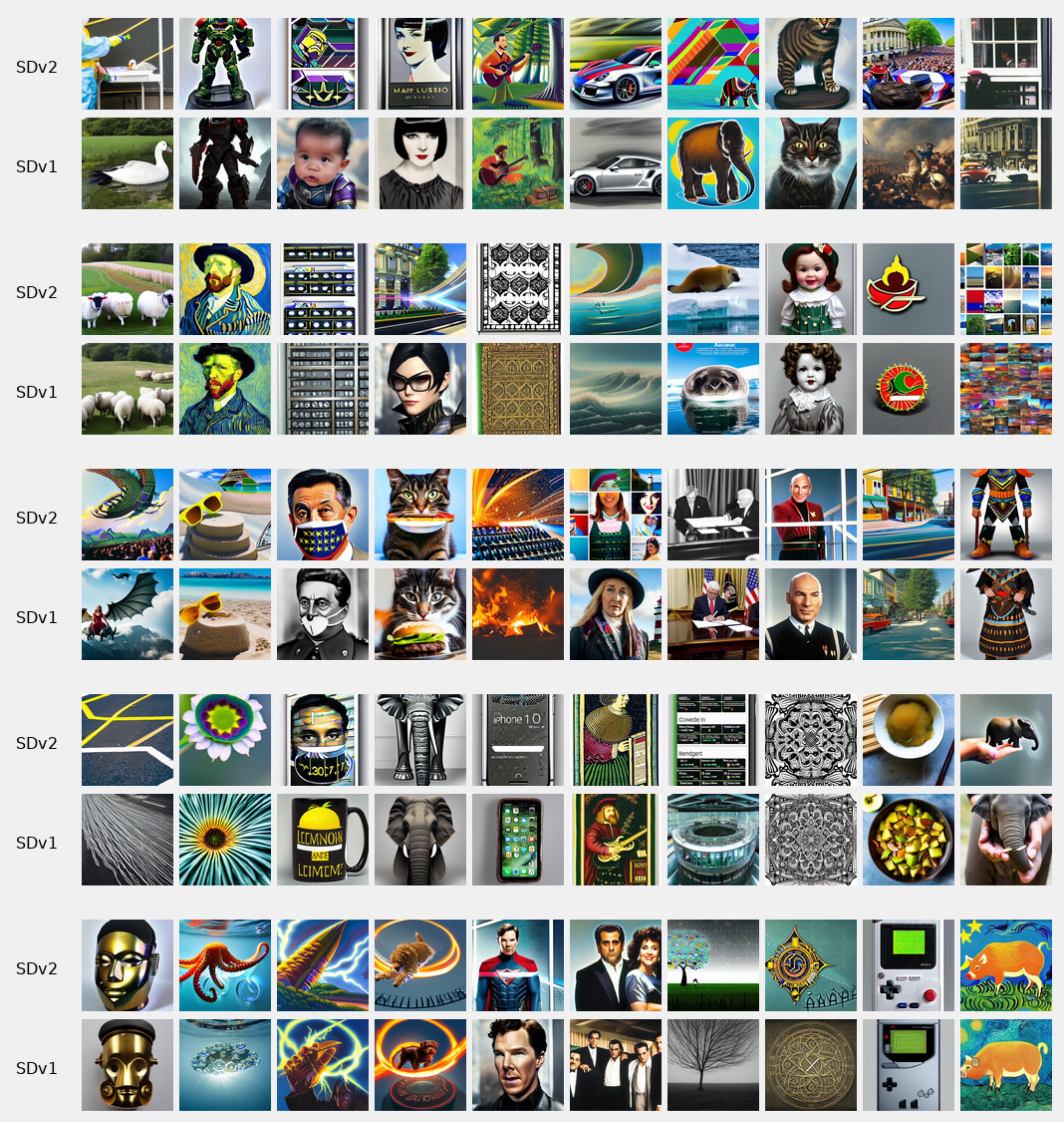}
\caption{Randomly sampled image pairs generated from SDv2 (top row) and 
SDv1 (bottom row) using the same DiffusionDB prompts. SDv2 consistently 
produces images with more vibrant, high-contrast colors and occasional 
frame-like white borders that are absent in SDv1 outputs.}
\label{fig:sd_comparison}
\end{figure}

\paragraph{Qualitative comparison} Figure~\ref{fig:sd_comparison} shows 
randomly sampled image pairs generated from SDv2 and SDv1 using the same 
DiffusionDB prompts. In each panel, SDv2 images (top row) and SDv1 
images (bottom row) are generated from identical prompts, allowing direct 
visual comparison. The examples clearly confirm our quantitative findings: 
SDv2-generated images display noticeably more vivid, high-contrast colors 
and frequently exhibit frame-like white borders, both of which are largely 
absent in SDv1 outputs.

\begin{table}[t]
\caption{Cross-dataset validation of CCDiff hypotheses for SDv2 vs.\ SDv1. 
Hypotheses proposed on PartiPrompts generalize to unseen DiffusionDB 
prompts with comparable AUROC.}
\label{tab:sd_cross}
\centering
\setlength{\tabcolsep}{3pt}
\begin{small}
\makebox[\columnwidth][c]{%
\begin{tabular}{lcc}
\toprule
Hypothesis (more true for SDv2) & Parti & DiffusionDB \\
\midrule
strong color contrast    & 0.6861 & 0.7083 \\
vibrant colors           & 0.7069 & 0.6994 \\
diagram-like images      & 0.6894 & 0.6809 \\
framed artworks          & 0.6350 & 0.6261 \\
single centered subjects & 0.5891 & 0.5998 \\
\bottomrule
\end{tabular}}
\end{small}
\vspace{-3mm}
\end{table}

\section{Memorability Experiment Details}
\label{app:memorability}
We use the LaMem dataset~\citep{ICCV15_Khosla}, 
where each image is assigned a memorability score by humans. We divide 
images into two groups: $\mathcal{D}_A$ (most memorable 25th percentile) 
and $\mathcal{D}_B$ (least memorable 25th percentile).

\paragraph{Qualitative findings} CCDiff recovers the broad categories 
reported by VisDiff: memorable images contain more ``humans'', 
``close-up views'', and ``humorous settings'', while providing 
finer-grained characterization: memorable images are associated with 
\emph{close-up, attention-grabbing foregrounds}, while forgettable images 
are dominated by \emph{low-saliency, background-dominant scenes}.

\paragraph{Classification analysis} We use CLIP to classify each LaMem 
test image against the top-25 CCDiff-derived difference descriptions 
(Table~\ref{tab:memorability_descriptions}) and assign a ``memorable'' 
or ``forgettable'' label based on the highest-scoring description. 
CCDiff achieves an accuracy of 87.06\%, compared to 89.8\% reported 
by VisDiff~\citep{VisDiff}.

\begin{table}[t]
\caption{Top-25 CCDiff-derived difference descriptions for memorable 
($\mathcal{D}_A$) and forgettable ($\mathcal{D}_B$) images on LaMem.}
\label{tab:memorability_descriptions}
\centering
\setlength{\tabcolsep}{3pt}
\begin{small}
\makebox[\columnwidth][c]{%
\begin{tabular}{lp{5cm}p{5cm}}
\toprule
\# & Memorable ($\mathcal{D}_A$) & Forgettable ($\mathcal{D}_B$) \\
\midrule
1  & close-up human body details & sunsets and dusky outdoor scenes \\
2  & close-up facial expressions & cloudy skies over landscapes \\
3  & humorous or exaggerated facial expressions & landscapes with water bodies \\
4  & tattoos or writing on human skin & rivers and water under cloudy skies \\
5  & human-object interactions in close-up & urban cityscapes \\
6  & attention-grabbing foreground subjects & city skylines at dusk \\
7  & disturbing or unusual close-up subjects & buildings under dramatic skies \\
8  & uncanny dolls or altered human-like figures & open scenery with distant subjects \\
9  & focus on specific body parts & expansive outdoor landscapes \\
10 & provocative or unusual body-focused imagery & scenic outdoor environments \\
11 & expressive portraits of individuals & desert or valley landscapes \\
12 & quirky or visually striking personal presentation & natural scenery with trees and water \\
13 & unconventional use of everyday items & afar views of buildings or architectural structures \\
14 & close-up of objects or body parts & environment-focused compositions \\
15 & images with a playful or unusual element & large outdoor background scenes \\
16 & fashion or personal style details & serene and tranquil environments \\
17 & artistic or unnaturally altered human features & stormy or overcast skies \\
18 & collectible or toy-like human figures & picturesque outdoor settings \\
19 & visually intense foreground compositions & background-dominant landscape imagery \\
20 & strong subject-centered imagery & low-subject-saliency outdoor scenes \\
21 & people in casual or humorous situations & agricultural fields and rural scenery \\
22 & detailed description of attire & mountain views from a distance \\
23 & pop culture references and themed costumes & calm waterfront scenes \\
24 & animated or cartoonish characters & clear daytime outdoor settings \\
25 & light-hearted or comedic elements & scenes with a serene and peaceful atmosphere \\
\bottomrule
\end{tabular}}
\end{small}
\vspace{-3mm}
\end{table}

\section{Asset Licenses}
\label{app:licenses}
The existing assets used in this paper have the following licenses:
\begin{itemize}
    \item CLIP (ViT-bigG-14): MIT License
    \item BLIP-2: MIT License
    \item BLIP (image-captioning-large): BSD-3-Clause License
    \item Kosmos: MIT License
    \item GIT: MIT License
    \item MetaShift: MIT License
    \item VisDiffBench: Apache-2.0 license
    \item MIMIC-CXR-JPG: PhysioNet Credentialed Health Data License 1.5.0
    \item CXR-CLIP: CC BY-NC 4.0
    \item DETR: Apache-2.0 License
    \item StableDiffusion V1/V2: CreativeML Open RAIL-M License
    \item LaMem: MIT License
    \item PartiPrompts: Apache-2.0 License
    \item DiffusionDB: CC0 1.0 License.
    \item LLaVA-1.5: Llama 2 Community License
    \item Vicuna-1.5: Llama 2 Community License
    \item ImageNet: Custom Research License (non-commercial research and educational use only)
    \item DTD: Available for research purposes
\end{itemize}

\section{Broader Impact}
\label{app:broader_impact}
\paragraph{Positive Societal Impacts} CCDiff enables efficient, interpretable discovery of dataset-level visual differences without relying on large-scale LLM inference, making it accessible in resource-constrained and privacy-sensitive environments. Its applicability to medical imaging (MIMIC-CXR) demonstrates potential for supporting clinical workflows, such as identifying systematic differences between patient cohorts, in settings where proprietary API access is infeasible. More broadly, CCDiff can assist in dataset auditing, model debugging, and fairness analysis by surfacing distributional differences that may otherwise go undetected.

\paragraph{Negative Societal Impacts} CCDiff's outputs are bounded by the candidate concept pool and may inherit biases from CLIP and BLIP pretrained representations, which could inadvertently surface or amplify stereotypical associations present in training data. In clinical or other high-stakes settings, automatically discovered differences should be validated by domain experts rather than used as standalone evidence, as incorrect outputs could lead to misleading conclusions. Additionally, since CCDiff surfaces differences based on the provided candidate concept pool, a malicious actor could curate this pool to selectively highlight spurious correlations while suppressing others, potentially framing dataset differences in misleading ways to support a predetermined narrative.

\section{Additional Details on BREEDS}
\label{app:breeds}

\paragraph{Dataset Setup} We construct a set difference captioning benchmark from BREEDS~\citep{santurkar2021breeds}, consisting of 50 paired image sets from sibling ImageNet superclasses, including \textit{dog vs.\ wolf}, \textit{car vs.\ truck}, and \textit{ape vs.\ monkey}. Each set contains 100 images, and the pairs span fine-grained to broad semantic differences. The two superclass names provide a clean, name-based ground-truth difference for each pair.

\paragraph{Implementation Details} We use the same pipeline and GPT-4-based evaluation protocol as VisDiffBench, described in Section~\ref{sec:Experimental Settings}.

\paragraph{Results} As shown in Table~\ref{tab:breeds}, CCDiff achieves 0.73 Acc@1 and 0.92 Acc@5, compared to 0.76 Acc@1 and 0.91 Acc@5 for VisDiff. These results demonstrate that CCDiff performs on par with VisDiff across the two metrics while avoiding LLM inference during core difference discovery.

\begin{table}[t]
\caption{Evaluation on the BREEDS-derived benchmark across 50 paired image sets with 100 images per set.}
\label{tab:breeds}
\centering
\setlength{\tabcolsep}{3pt}
\begin{small}
\begin{tabular}{lcc}
\toprule
Method & Acc@1 & Acc@5 \\
\midrule
VisDiff & \textbf{0.76} & 0.91 \\
CCDiff  & 0.73 & \textbf{0.92} \\
\bottomrule
\end{tabular}
\end{small}
\vspace{-3mm}
\end{table}

\section{Additional Details on Abstract Visual Differences}
\label{app:abstract_differences}

\paragraph{DTD Setup} We further evaluate CCDiff on the Describable Textures Dataset (DTD)~\citep{cimpoi2014describingtextures}. We construct 50 paired image-set comparisons from distinct texture categories, including \emph{striped vs.\ dotted} and \emph{cracked vs.\ lacelike}, with 100 images per set. We use a texture vocabulary as the candidate concept pool and follow the same GPT-4-based evaluation protocol described in Section~\ref{sec:Experimental Settings}.

\paragraph{Results} As shown in Table~\ref{tab:dtd}, CCDiff identifies the distinctive texture with high accuracy, reaching up to 0.89 Acc@1 and 0.99 Acc@5. These results demonstrate that CCDiff extends naturally to fine-grained, abstract texture differences.

\begin{table}[t]
\caption{Performance of CCDiff on the DTD-derived texture benchmark across 50 paired category sets with 100 images per set.}
\label{tab:dtd}
\centering
\setlength{\tabcolsep}{3pt}
\begin{small}
\begin{tabular}{lcc}
\toprule
Method & Acc@1 & Acc@5 \\
\midrule
CCDiff & 0.89 & 0.99 \\
\bottomrule
\end{tabular}
\end{small}
\vspace{-3mm}
\end{table}

\begin{figure}[t]
\centering
\includegraphics[width=\linewidth]{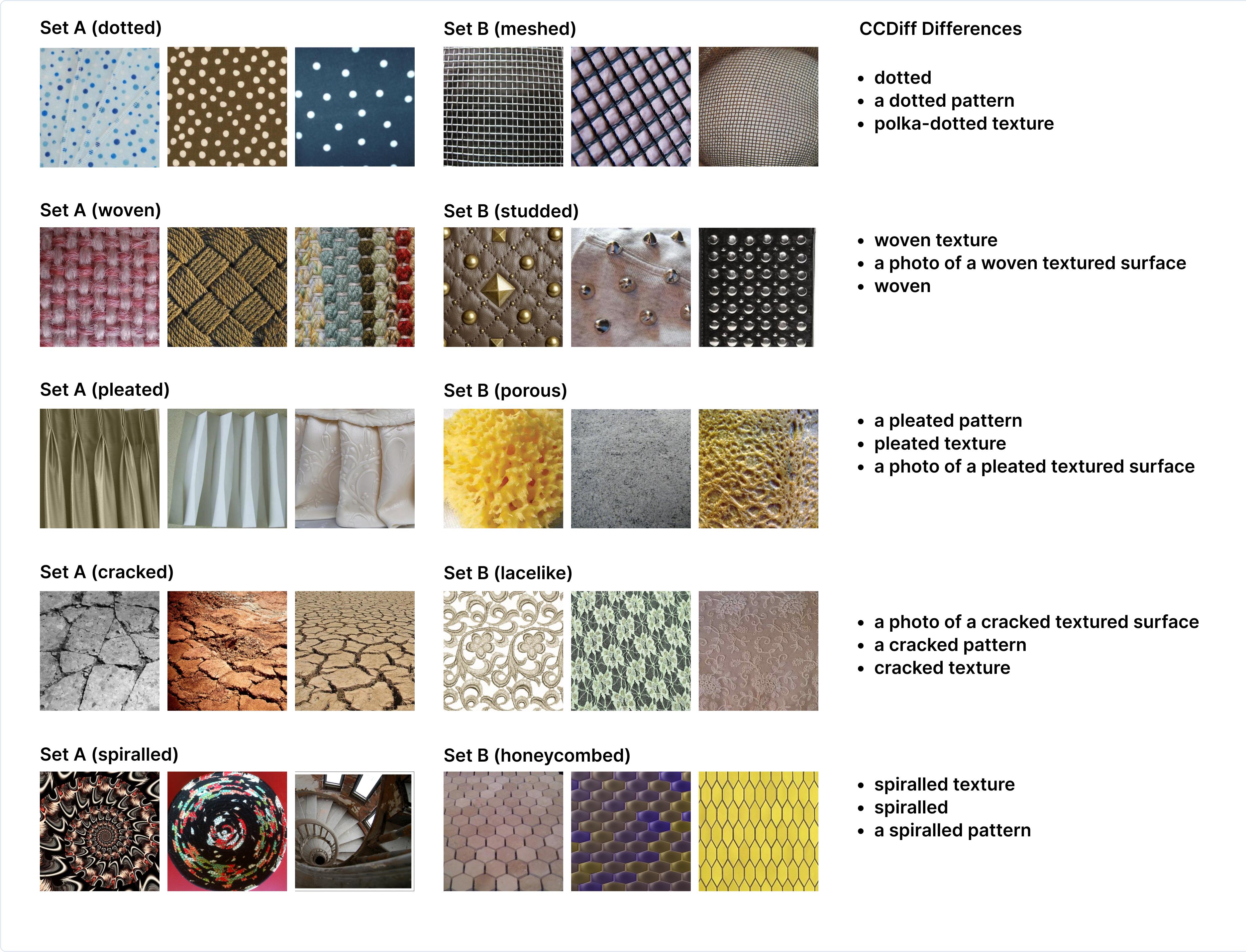}
\caption{Qualitative examples on DTD. Each row shows Set A, Set B, and the differences discovered by CCDiff for Set A relative to Set B.}
\label{fig:dtd}
\end{figure}

\paragraph{Qualitative Results} Figure~\ref{fig:dtd} presents five representative comparisons, including dotted vs.\ meshed, woven vs.\ studded, pleated vs.\ porous, cracked vs.\ lacelike, and spiralled vs.\ honeycombed. For each pair, CCDiff outputs descriptions that capture the distinctive texture of Set A relative to Set B.

\paragraph{Limitations on Image Distortions} We have not explicitly benchmarked image distortions such as blur, noise, or compression. CCDiff surfaces a difference only when the candidate concept and the corresponding visual pattern are aligned in the embedding space, and this alignment comes from the underlying vision-language model, CLIP, which was not trained explicitly to align such low-level patterns with text. Therefore, even with a distortion vocabulary, CCDiff may not recover these axes reliably. Inverse-CCA itself is a general algorithm for discovering distinctive features between image sets, but its reach is bounded by the image-text alignment of the foundation model on which it is built. This limitation therefore stems from the underlying vision-language foundation model.

\newpage
\section*{NeurIPS Paper Checklist}

\begin{enumerate}

\item {\bf Claims}
    \item[] Question: Do the main claims made in the abstract and introduction accurately reflect the paper's contributions and scope?
    \item[] Answer: \answerYes{}
    \item[] Justification: The contributions stated in the abstract and Section~1 (lines 65--72), a training-free framework with significantly reduced LLM dependence, for set difference captioning, the novel inverse use of CCA, and the superior or competitive accuracy on benchmarks, are supported by the method (Section~3) and experiments on VisDiffBench, Metashift and MIMIC-CXR (Sections~4.2--4.5).

\item {\bf Limitations}
    \item[] Question: Does the paper discuss the limitations of the work performed by the authors?
    \item[] Answer: \answerYes{}
    \item[] Justification: Section~5 (``Limitations'') explicitly discusses that CCDiff's discoverable differences are bounded by the coverage and quality of its candidate concept pool, articulates the trade-off between expressive flexibility and efficiency, and acknowledges that output differences may retain shared context alongside true distinctions --- a challenge inherent to other methods as well, in set-level difference discovery.

\item {\bf Theory assumptions and proofs}
    \item[] Question: For each theoretical result, does the paper provide the full set of assumptions and a complete (and correct) proof?
    \item[] Answer: \answerNA{}
    \item[] Justification: The paper does not introduce new theorems or formal theoretical results. Section~3 derives a procedural algorithm rather than proving theoretical guarantees.

    \item {\bf Experimental result reproducibility}
    \item[] Question: Does the paper fully disclose all the information needed to reproduce the main experimental results of the paper to the extent that it affects the main claims and/or conclusions of the paper (regardless of whether the code and data are provided or not)?
    \item[] Answer: \answerYes{}
    \item[] Justification: Algorithm~1 specifies the full CCDiff procedure, Sections~3.2--3.6 describe each stage in detail, Section~4.1 lists the backbones, captioner, top-$k$, weighting parameter $\alpha$, and evaluation protocol for VisDiffBench, similarly 4.4 and 4.5 respectively for MetaShift and MIMIC-CXR dataset. Appendices~F and~G documents the MetaShift and MIMIC-CXR paired-sets dataset construction details.

\item {\bf Open access to data and code}
    \item[] Question: Does the paper provide open access to the data and code, with sufficient instructions to faithfully reproduce the main experimental results, as described in supplemental material?
    \item[] Answer: \answerYes{}
    \item[] Justification: Code is provided as part of the supplementary material, along with instructions to reproduce the main experimental results.

\item {\bf Experimental setting/details}
    \item[] Question: Does the paper specify all the training and test details (e.g., data splits, hyperparameters, how they were chosen, type of optimizer) necessary to understand the results?
    \item[] Answer: \answerYes{}
    \item[] Justification: All training and test details are specified in Section~4.1 (backbone, captioner, hyperparameters, evaluation protocol) and Sections~4.4--4.5 and Appendices~F--G for MetaShift and MIMIC-CXR. CCDiff is training-free, so optimizer details are not applicable.

\item {\bf Experiment statistical significance}
    \item[] Question: Does the paper report error bars suitably and correctly defined or other appropriate information about the statistical significance of the experiments?
    \item[] Answer: \answerYes{}
    \item[] Justification: Appendix~\ref{app:statistical_analysis} reports 95\% bootstrap confidence intervals over image-set pairs and paired-bootstrap significance tests for the VisDiffBench results. It identifies the image-set pairs as the resampling unit, reports confidence intervals and $p$-values, and discusses the limitation of having 50 pairs per split. The Pairing Stability analysis in Appendix~\ref{app:ablation_study} also reports mean $\pm$ standard deviation across 5 runs with different random modulo pairings.

\item {\bf Experiments compute resources}
    \item[] Question: For each experiment, does the paper provide sufficient information on the computer resources (type of compute workers, memory, time of execution) needed to reproduce the experiments?
    \item[] Answer: \answerYes{}
    \item[] Justification: All experiments were conducted on a single NVIDIA GeForce RTX 3090 (24\,GB). Runtime and memory details are provided in Section~4.3.
    
\item {\bf Code of ethics}
    \item[] Question: Does the research conducted in the paper conform, in every respect, with the NeurIPS Code of Ethics \url{https://neurips.cc/public/EthicsGuidelines}?
    \item[] Answer: \answerYes{}
    \item[] Justification: The work uses only publicly available datasets: VisDiffBench~\citep{VisDiff}, MetaShift~\citep{liang2022metashiftdatasetdatasetsevaluating}, and MIMIC-CXR-JPG~\citep{johnson2019mimiccxrjpglargepubliclyavailable}, which is a credentialed-access medical dataset available through PhysioNet and properly cited. No new human-subjects data was collected, no personally identifiable information is used or disclosed, and the research does not involve any form of human annotation or crowdsourcing. The method is designed for dataset auditing and model analysis, with no apparent potential for direct harm. The paper presents no deviation from the NeurIPS Code of Ethics.

\item {\bf Broader impacts}
    \item[] Question: Does the paper discuss both potential positive societal impacts and negative societal impacts of the work performed?
    \item[] Answer: \answerYes{}
    \item[] Justification: Both positive and negative societal impacts are discussed in Appendix~L (Broader Impact). Positive impacts include enabling efficient dataset auditing, model debugging, and clinical workflow support in resource-constrained settings. Negative impacts include potential bias amplification from pretrained representations and possible misuse to selectively highlight spurious correlations.
    
\item {\bf Safeguards}
    \item[] Question: Does the paper describe safeguards that have been put in place for responsible release of data or models that have a high risk for misuse (e.g., pre-trained language models, image generators, or scraped datasets)?
    \item[] Answer: \answerNA{}
    \item[] Justification: The paper releases no high-risk artifacts: CCDiff is a training-free analysis pipeline built on top of already-public foundation models (CLIP, BLIP-2, CXR-CLIP), and no pretrained generator, dataset, or new high-risk model is introduced.

\item {\bf Licenses for existing assets}
    \item[] Question: Are the creators or original owners of assets (e.g., code, data, models), used in the paper, properly credited and are the license and terms of use explicitly mentioned and properly respected?
    \item[] Answer: \answerYes{}
    \item[] Justification: All third-party assets are credited via citation throughout the paper. License details for all assets are explicitly listed in Appendix~K.

\item {\bf New assets}
    \item[] Question: Are new assets introduced in the paper well documented and is the documentation provided alongside the assets?
    \item[] Answer: \answerYes{}
    \item[] Justification: Code is provided in the supplementary material with instructions to reproduce the main experimental results.

\item {\bf Crowdsourcing and research with human subjects}
    \item[] Question: For crowdsourcing experiments and research with human subjects, does the paper include the full text of instructions given to participants and screenshots, if applicable, as well as details about compensation (if any)? 
    \item[] Answer: \answerNA{}
    \item[] Justification: The work does not involve any crowdsourcing experiments or new human-subjects data collection.

\item {\bf Institutional review board (IRB) approvals or equivalent for research with human subjects}
    \item[] Question: Does the paper describe potential risks incurred by study participants, whether such risks were disclosed to the subjects, and whether Institutional Review Board (IRB) approvals (or an equivalent approval/review based on the requirements of your country or institution) were obtained?
    \item[] Answer: \answerNA{}
    \item[] Justification: The paper conducts no new human-subjects research; it relies on the previously released, de-identified MIMIC-CXR-JPG dataset, whose original collection and IRB oversight were handled by its creators.

\item {\bf Declaration of LLM usage}
    \item[] Question: Does the paper describe the usage of LLMs if it is an important, original, or non-standard component of the core methods in this research? Note that if the LLM is used only for writing, editing, or formatting purposes and does \emph{not} impact the core methodology, scientific rigor, or originality of the research, declaration is not required.
    \item[] Answer: \answerYes{}
    \item[] Justification: LLM usage is fully disclosed throughout the paper. GPT-4 is used as an automated evaluator for VisDiffBench, MetaShift, and MIMIC-CXR (Sections~4.1, 4.4, and~4.5), and for MIMIC-CXR paired-set construction (Appendix~G), with exact prompts shown in the appendix. BLIP-2 is used as a lightweight captioning model for candidate concept generation (Section~3.3). The core CCDiff method (inverse-CCA filtering and ranking) does not rely on any LLM.

\end{enumerate}
\end{document}